\documentclass[10pt,twocolumn,letterpaper]{article}

\usepackage[pagenumbers]{cvpr}
\usepackage{placeins}
\usepackage{tabularx}
\usepackage{microtype}
\usepackage{float}
\usepackage{fancyhdr}
\definecolor{cvprblue}{rgb}{0.21,0.49,0.74}
\usepackage[pagebackref,breaklinks,colorlinks,allcolors=cvprblue]{hyperref}

\def\confName{CVPR}
\def\confYear{2027}

\fancypagestyle{arxivfirst}{%
  \fancyhf{}%
  \fancyfoot[L]{\footnotesize$^{\dagger}$Corresponding authors.}%
  \fancyfoot[C]{\thepage}%
}

\title{CCPL: Continuous Causal Predictive Learning for Spatially Queryable Visual Representations}

\author{%
Changho Choi$^{1}$, Jangha Lee$^{2}$, Sung Ju Lee$^{2}$, Jaeyoon Jung$^{3}$,\\
June Young Yi$^{2}$, Minho Luke Kim$^{4}$, Jinkyu Kim$^{1,\dagger}$, Youngjae Yu$^{2,\dagger}$\\[4pt]
$^{1}$Korea University \quad $^{2}$Seoul National University\\
$^{3}$Maum.ai \quad $^{4}$Massachusetts Institute of Technology%
}

\begin{document}
\maketitle
\thispagestyle{arxivfirst}

\begin{abstract}
We introduce Continuous Causal Predictive Learning (CCPL), a self-supervised objective for learning spatially queryable representations from sequential local observations.
A recurrent observer integrates local glimpses, while a flow-matching predictor models the next glimpse latent conditioned on the observer's history feature and a continuous relative pan-and-zoom move.
After pretraining, the same history feature can answer different relative-move queries without updating the observer.
On ImageNet, spatial-query error decreases with observation history and increases when the memory is reset or the query-move conditioning is shuffled.
The frozen model also runs beyond its training image size and history length, although linear-probe accuracy on its final feature declines.
The frozen predictor supplies a category-label-free reward for a separate explorer, which reduces spatial-query error on all three base scans we evaluate.
Spatial prediction and recognition favor different scans: several lattice scans recognize better despite higher spatial-query error, and the explorer’s single-walk final-feature advantage reverses under multi-walk feature averaging.
Spatial prediction quality and the recognition value of acquired observations therefore have to be evaluated separately.
\end{abstract}

\section{Introduction}
\label{sec:introduction}

% Imagine a model that looks at an image one small glimpse at a time, moving its view across the image and zooming in or out.
We study whether a model observing an image through sequential local glimpses can retain a representation that answers spatial queries beyond its observation trajectory.
% After each glimpse, it updates a fixed-size representation that keeps what it has seen so far and from which it can imagine the parts of the scene it has not yet seen.
After each glimpse, a recurrent observer updates fixed-size memories and outputs a history feature for spatial prediction.
% Such a model is not tied to a fixed input format: it can look at images of any size and shape, and its representation can be read out after any number of glimpses.
We introduce Continuous Causal Predictive Learning (CCPL), a self-supervised objective for predicting the next glimpse latent from this feature and a continuous relative pan-and-zoom move.
% We learn such a representation through self-supervision alone: a sequential vision encoder is trained to predict each next glimpse from the glimpses before it.
Each glimpse is a \(16{\times}16\)-pixel view of a square region whose position and size change continuously as the model pans and zooms.
After pretraining, the same history feature can answer different relative-move queries without updating the observer.
% The prediction is conditioned on where the view will move and how far it will zoom, so the trained representation can later be asked what the model would see at any position and scale, including places it has never looked.
The image itself supplies the prediction targets, without category labels.
% The image itself supplies every target; no labels or other external information are involved.
% We call this learning problem \emph{Continuous Causal Predictive Learning} (CCPL).

We evaluate spatial-query prediction separately from frozen-feature recognition, asking whether observations that improve one also improve the other.
% We pretrain CCPL on ImageNet and study the resulting model in four steps.
% We first test what it can predict from a partial history of glimpses, and whether those predictions depend on the history and on the queried move.
% We then run the same frozen model on larger images and on longer glimpse histories than it saw in training.
% Next, we use its prediction error as a label-free reward to train a separate explorer that chooses where to look.
% Finally, we ask whether the views that minimize spatial-query error also make a scene's category easiest to recognize.

% Learning by prediction has a long history.
% A model that predicts its input well can compress it, and the reverse also holds~\citep{shannon1951prediction,deletang2024compression}.
% A recurrent history compressor builds on this link: a hierarchy of recurrent networks in which each level learns to predict its next input and passes only the inputs it failed to predict to the level above~\citep{schmidhuber1992history}.
% Next-token prediction in large language models applies the same principle at scale~\citep{brown2020gpt3}, and in vision, context encoders and masked autoencoders learn transferable features by predicting withheld image content~\citep{pathak2016context,he2022mae}.
% Prediction needs no semantic labels, yet it pressures a representation to retain what it has seen.
% Whether the retained information also supports recognition, and whether it is \emph{linearly accessible}, are empirical questions, so we measure spatial-query error and frozen-feature recognition separately.

\begin{figure*}[t]
    \centering
    \includegraphics[width=\linewidth]{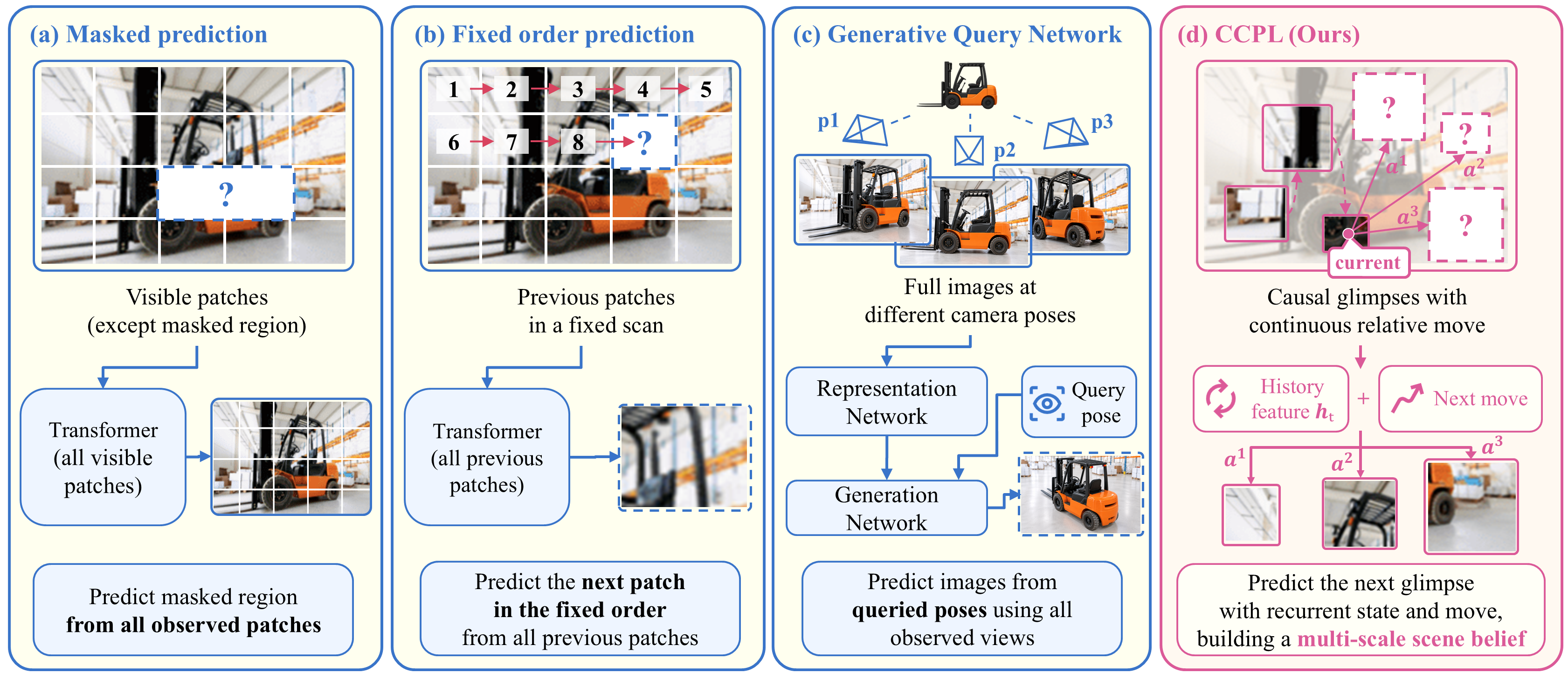}
    \caption{\textbf{Comparison of previous methods and the CCPL framework.} Prior objectives specify the target through a masked region (a), a fixed scan order (b), or a queried full-view pose (c).
    In contrast, CCPL accumulates a causal history of local glimpses and predicts the next glimpse from a continuous relative move (d). Thus, the same history feature can answer multiple queries, including at positions and scales not observed in the trajectory.}
    \label{fig:teaser}
\end{figure*}

CCPL differs from prior predictive objectives in how the prediction target is specified (Figure~\ref{fig:teaser}).
% Masked autoencoders identify targets by mask position on a fixed patch grid, AIM binds prediction to a fixed raster order, and CPC to future positions in an observed sequence~\citep{he2022mae,elnouby2024aim,oord2018cpc}.
%Masked prediction specifies targets by grid position, while fixed-order prediction ties targets to a scan sequence~\citep{he2022mae,elnouby2024aim,oord2018cpc}.
Masked prediction specifies targets by grid position, as in MAE~\citep{he2022mae}, whereas autoregressive prediction ties targets to a fixed sequence order, as in AIM~\citep{elnouby2024aim}.
% The Generative Query Network instead renders a full view from a specified camera pose, showing that a predictive representation can expose a spatial-query interface~\citep{eslami2018gqn}.
The Generative Query Network (GQN) renders a full view at a queried camera pose~\citep{eslami2018gqn}.
CCPL applies a spatial-query interface to a causal history of local glimpses using continuous relative pan and zoom.
% CCPL brings that interface to partial, sequential observation by conditioning each prediction on a real-valued relative pan and zoom.
% Because a finite budget of glimpses limits what can be seen, which views are acquired also determines what can later be predicted or recognized.

% Concretely, the representation is the output feature of MambaEye~\citep{choi2026mambaeye}, a size-agnostic vision encoder whose recurrent layers update fixed-size memories once per glimpse; we extend its relative planar pan with a log-scale channel for zoom.
Our observer uses MambaEye~\citep{choi2026mambaeye} with an added log-scale input for zoom, maintaining internal recurrent memories and exposing a history feature for prediction.
% The CCPL objective does not itself require recurrence.
A frozen, non-quantized patch codec maps each glimpse to a continuous latent target, rather than a finite codebook index as in codebook-based image generation~\citep{esser2021taming}, and a flow-matching predictor models the next latent from the history feature and the planned move.
Thus ``continuous'' describes both the visual target and the query condition, and ``causal'' means that no future observation reaches the history feature that predicts it.
During pretraining, glimpse trajectories follow a random walk with randomized step sizes and zoom, so the model sees a wide range of continuous moves and scales rather than one fixed scan path.

Because every glimpse costs the same, the cost of CCPL does not depend on image size.
Pretraining resizes each image so that its long side falls anywhere from \(256\) to \(1024\) pixels, and a single model trains on all of these sizes at a cost that grows with the number of glimpses, not with image area.
% A Vision Transformer, in contrast, tiles the image into a fixed patch grid, so its token count grows with image area, and changing resolution requires interpolating its position embeddings~\citep{dosovitskiy2021vit} or architectural variants that train across patch sizes or native resolutions~\citep{beyer2023flexivit,dehghani2023navit}.
At evaluation, the same frozen CCPL model runs unchanged on images of up to \(2048{\times}2048\) pixels and on histories of \(4096\) glimpses, four times its training length.
Its full history predicts early-observed regions better than its most recent \(1024\) glimpses alone.
In both settings, however, a linear head reads less class information from its final feature.
%(Section~\ref{sec:variable-size}).

% Because the frozen predictor can be queried at independently specified poses, its error also scores how much of a scene the current representation already explains.
% As an application, we freeze the codec, observer and predictor and train a separate explorer whose only reward is this error after its final glimpse, normalized by the error of a random scan; the targets come from the ImageNet training images without class labels.
% We then fit classification heads on the frozen features its glimpses induce, asking whether views chosen only to reduce spatial-query error also make class information accessible.
% They do not in general: the scans with the lowest spatial-query error and the scans that recognize best differ, and the explorer's recognition gain over a random walk, present in the final feature of a single walk, reverses once features from several walks are averaged.
We compute spatial-query error by comparing predicted glimpses with targets from the full training image.
With the codec, observer, and predictor frozen, a separate explorer is trained to minimize normalized terminal spatial-query error, without category labels in its reward.
We then fit recognition heads on the frozen history features; development labels are also used to select the explorer checkpoints evaluated in Table~\ref{tab:acquisition}.
Learned scans have the lowest spatial-query error among the evaluated scans, but several lattice scans recognize better; the explorer's single-walk final-feature advantage also reverses under multi-walk feature averaging.
Spatial-query error and recognition therefore have to be evaluated separately.

\vspace{-10pt}

\begin{figure*}[t]
    \centering
    \includegraphics[width=\linewidth]{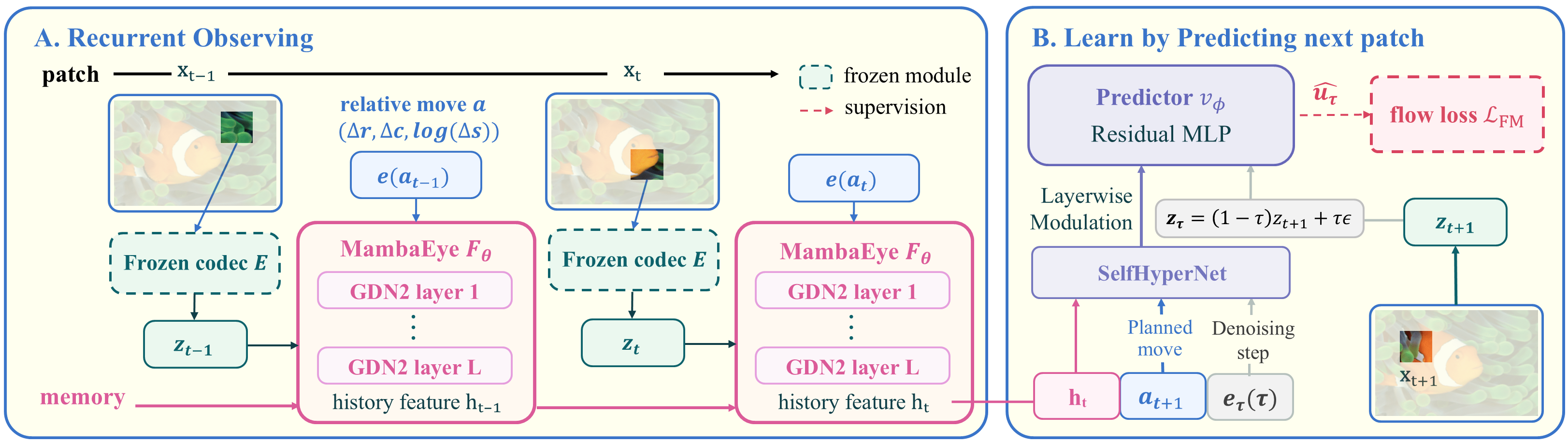}
    \caption{\textbf{CCPL: observation and prediction.} (A) MambaEye integrates encoded glimpses and continuous relative moves. (B) Conditioned on the resulting history feature and a planned move, a flow-matching predictor predicts the next glimpse latent.}
    \label{fig:ccpl-stages}
\end{figure*}

\paragraph{Contributions.}
\begin{itemize}[leftmargin=1.2em]
    % \item \textbf{A continuous query interface for causal visual prediction.}
    % CCPL predicts a continuous local observation latent from a causal glimpse history and a continuous relative move, turning a partial observation state into a spatially queryable representation, trained without labels on images of varying size at a cost linear in the number of glimpses.
    \item A continuous relative-move interface for predicting local observations from a causal glimpse history.
    % \item \textbf{Operational diagnostics of the queryable representation.}
    % On a frozen CCPL model, spatial-query error falls with longer histories and rises when the recurrent state is reset or the query-move conditioning is shuffled, and the model runs beyond its training length and image size, although linear recognition from its final feature drops there.
    \item Reuse of a frozen spatial-query predictor as the category-label-free reward for a separately trained explorer.
    \item An empirical separation between acquisition strategies that favor spatial prediction and those that favor recognition.
    % \item \textbf{The frozen predictor as a label-free scorer.}
    % Its normalized terminal spatial-query error is the entire reward for a separately trained explorer; learned scans reach the lowest spatial-query error among all evaluated scans, without retraining the representation.
\end{itemize}

\section{Related work}
\label{sec:related-work}

\paragraph{Predictive self-supervised learning.}
% Predicting withheld content is an established source of transferable features, and CCPL belongs to this family.
%the branch of visual self-supervised learning CCPL belongs to.
Prediction and compression are closely linked: a model that predicts its input well can compress it, and the reverse also holds~\citep{shannon1951prediction,deletang2024compression}.
Schmidhuber's history compressor builds on this link with a hierarchy of recurrent networks, where each level predicts its next input and passes only unpredicted inputs upward~\citep{schmidhuber1992history}.
Next-token prediction in large language models applies the same principle at scale~\citep{brown2020gpt3}, and context encoders learn transferable visual features by predicting withheld image regions~\citep{pathak2016context}.
Contrastive predictive coding (CPC) predicts future latents from an
autoregressive context~\citep{oord2018cpc}, and autoregressive image models (AIM) extend this idea to patch sequences under a fixed raster order~\citep{elnouby2024aim} over the patch-token interface of ViT~\citep{dosovitskiy2021vit}.
Masked autoencoders (MAE) reconstruct missing pixels from sparse visible context~\citep{he2022mae}, while I-JEPA predicts target \emph{embeddings} instead of pixels~\citep{assran2023ijepa}. 
% CCPL pretraining also uses externally sampled trajectories, so the difference is not that our observations are chosen during pretraining; it is the conditioning interface.  Each prediction names a continuous relative movement, where AIM, for instance, factorizes over a raster order fixed across all images, and it is that movement conditioning which lets the frozen predictor score spatial queries afterwards and so supervise a separate, observation-dependent policy. 
CCPL pretrains on random-walk trajectories, but specifies each prediction by a continuous relative move rather than a mask position or a fixed scan order. Unlike I-JEPA, CCPL models frozen codec latents with a generative flow objective rather than predicting learned target embeddings. Figure~\ref{fig:teaser} contrasts these target specifications.
% , and Supplementary Table~\ref{tab:ssl-comparison} lists them side by side. 
% Reported frozen-feature results across these methods are not directly comparable because their readout protocols differ.

\vspace{-10pt}
\paragraph{Queryable representations and reusable predictors.}
GQN builds a scene representation from pairs of observed views and viewpoints and renders a view at a queried pose not among the observations~\citep{eslami2018gqn}.
% This serves as the closest precedent for CCPL's spatial-query readout.
V-JEPA~2~\citep{assran2025vjepa2} freezes a predictively pretrained video encoder and trains an action-conditioned predictor on top for image-goal planning; CCPL applies the same freeze-then-reuse pattern to glimpse acquisition.
% Our observer builds on MambaEye~\citep{choi2026mambaeye}, a size-agnostic causal glimpse encoder with relative planar pose embeddings with a log-scale channel added, and replaces its recognition curriculum with relative move conditioned next-glimpse prediction.
% Flow matching~\citep{lipman2023flow} and Gated DeltaNet-2~\citep{hatamizadeh2026gdn2} are used as existing components.

\vspace{-10pt}
\paragraph{Choosing observations.}
% Active perception studies how an observer selects where and at what scale to look~\citep{bajcsy1988active}. 
Recurrent attention models process partial observations sequentially, typically trained with a supervised recognition reward~\citep{mnih2014recurrent}.
A closer line treats exploration as \emph{active observation completion}.
% In the look-around setting, \citet{jayaraman2018lookaround} reward an agent for reconstructing unobserved views under a limited view budget without manual labels, then transfer the policy to recognition, and \citet{ramakrishnan2019lookaround} extend this to glimpse sequences.
\citet{jayaraman2018lookaround} and \citet{ramakrishnan2019lookaround} learn exploration from observation-completion rewards and study transfer to recognition.
% \citet{seifi2019looknext} drive exploration from spatial reconstruction error and classify scenes from the views collected, and \citet{seifi2021glatex} select glimpses with self-attention trained through downstream task losses rather than reinforcement learning.
\citet{seifi2019looknext} use reconstruction error for exploration, while \citet{seifi2021glatex} train glimpse selection through downstream task losses.
% These approaches use discrete viewgrids, but AdaGlimpse~\citep{pardyl2024adaglimpse} instead learns \emph{continuous} glimpse position and scale with a task-loss reward, jointly training the encoder with the agent.
AdaGlimpse~\citep{pardyl2024adaglimpse} learns \emph{continuous} glimpse position and scale jointly with an encoder using a task-loss reward.
% Thus, label-free completion rewards, policy transfer, and continuous pan/zoom actions are not individually new in CCPL.
% Our focus is narrower: a \emph{separately pretrained} causal next-glimpse predictor is frozen as an independent spatial-query scorer, and the resulting frozen observer and explorer are evaluated through linear recognition. 
CCPL freezes a \emph{separately pretrained} next-glimpse predictor and uses its spatial-query error to train an explorer.
% Because AdaGlimpse trains its encoder with task-specific supervision, whereas our recognition heads read a frozen observer, its published results are not directly comparable to our protocol.
Published recognition scores across these methods use different training and readout protocols, so we do not treat them as matched baselines.

\section{Method}
\label{sec:method}
CCPL repeats one training step: take a glimpse, update the history feature, plan a move, predict the latent of the glimpse the move will reveal, and score that prediction once the glimpse is taken (Figure~\ref{fig:ccpl-stages}).
Section~\ref{sec:observation} follows this step in order, and Section~\ref{sec:trajectories} describes the trajectories and image geometry used during pretraining.
Sections~\ref{sec:scene-query}--\ref{sec:readout} then use the trained, frozen model: as a spatial-query scorer, as the reward for a separate explorer, and as features for recognition.
Further details of the predictor conditioning, the trajectory geometry and recurrent update, and the predictor growth recipe are in Appendices~\ref{app:architecture}, \ref{app:ssl-details}, and \ref{app:predictor-grow}, respectively.

\subsection{One training step}
\label{sec:observation}

\paragraph{Glimpse.}
Let \(I\) be an image of arbitrary size, mirrored endlessly at its edges (Section~\ref{sec:trajectories}), and let \(p_t=(r_t,c_t,s_t)\) be the sensor pose at step \(t\): row, column, and scale.
A glimpse is extracted as a local observation \(x_t=\mathcal{G}(I,p_t)\in\mathbb{R}^{3\times P\times P}\) by ROI alignment, with \(P{=}16\); at scale \(s_t\) the glimpse covers an \(s_tP{\times}s_tP\) region resampled to \(P{\times}P\) pixels.
A frozen, non-quantized patch VAE \(E\)~\citep{kingma2014vae} maps each glimpse to its deterministic posterior-mean latent \(z_t=E(x_t)\in\mathbb{R}^{d_z}\), \(d_z{=}128\).
No codebook lookup or discrete tokenization is applied, and the codec stays frozen throughout (Appendix~\ref{app:codec}).

\vspace{-10pt}
\paragraph{History-feature update.}
The observer \(F_\theta\) is a MambaEye backbone~\citep{choi2026mambaeye} whose mixing layers are Gated DeltaNet-2 (GDN2)~\citep{hatamizadeh2026gdn2}.
We pretrain it at three sizes: CCPL-S, CCPL-B, and CCPL-L have hidden width \(256\), \(512\), and \(1024\) and depth \(6\), \(12\), and \(24\), respectively. Each name refers to the whole pretrained model, observer and predictor, trained with the same recipe.
Each layer \(\ell\) carries a fixed-size, matrix-valued memory \(S_t^{(\ell)}\).
Given the current latent and the move \(a_t\) that brought the sensor to \(p_t\) (Equation~\ref{eq:action}), the observer updates these memories and outputs the history feature \(h_t\):
\vspace{-5pt}
\begin{equation}
\begin{aligned}
    \bigl(h_t,\,\{S_t^{(\ell)}\}_\ell\bigr)
    &=
    F_\theta\!\bigl(\{S_{t-1}^{(\ell)}\}_\ell,\, z_t,\, e(a_t)\bigr),\\
    h_t &\;\perp\; x_{>t}\;\big|\; x_{\le t},\, a_{\le t}.
\end{aligned}
    \label{eq:causal-state}
\end{equation}
In Equation~\ref{eq:causal-state}, the layer memories \(S_t^{(\ell)}\) are internal; the history feature \(h_t\) is what the predictor, the explorer policy, and the readout consume.
It is computed only from glimpses and moves available up to step \(t\), and its size does not depend on \(t\) or on the image size.

\vspace{-10pt}
\paragraph{Move.}
The move consists of three real values.
\begin{equation}
    a_{t+1}
    =
    \Bigl(
      \tfrac{r_{t+1}-r_t}{s_t P},\;
      \tfrac{c_{t+1}-c_t}{s_t P},\;
      \log\tfrac{s_{t+1}}{s_t}
    \Bigr).
    \label{eq:action}
\end{equation}
The first two coordinates are MambaEye's relative pan in units of the current glimpse width. CCPL adds the third, a relative log-scale change for zoom.
The third coordinate is the \emph{executed} increment, after any scale reflection (Section~\ref{sec:trajectories}).
A sinusoidal embedding \(e(a_t)\) is shared by the observer and the predictor.
The model never receives an absolute position or the image size, only these relative moves.

\vspace{-10pt}
\paragraph{Prediction and loss.}
Given \(h_t\) and the planned move \(a_{t+1}\), the predictor \(v_\phi\) models the latent \(z_{t+1}\) of the glimpse the move will reveal, using conditional flow matching~\citep{lipman2023flow}.
We sample \(\epsilon\sim\mathcal{N}(0,I)\) and a logit-normal flow time \(\tau\in(0,1)\) (Appendix~\ref{app:ssl-details}), set \(z_\tau=(1-\tau)z_{t+1}+\tau\epsilon\) and \(u_\tau=\epsilon-z_{t+1}\), and minimize
\vspace{-5pt}
\begin{equation}
    \mathcal{L}_{\mathrm{FM}}
    =
    \mathbb{E}_{t,\tau,\epsilon}
    \frac{1}{d_z}
    \bigl\|
      v_\phi\!\bigl(z_\tau,\,\tau,\,h_t,\,e(a_{t+1})\bigr) - u_\tau
    \bigr\|_2^2 .
    \label{eq:flow-loss}
\end{equation}
The loss trains the observer \(F_\theta\) and the predictor \(v_\phi\) jointly; gradients through \(h_t\) push the observer to keep what is needed to predict the next glimpse for a given move.
The predictor is a residual MLP that conditions on \(h_t\), the move embedding, and the flow timestep through SelfHyper, a block we designed for this model.
SelfHyper is a low-rank multiplicative layer: it projects its input to rank \(r\), multiplies the projection elementwise by a gate computed from the same input, and projects back, so each input sets its own transformation; the codec uses the same block (Appendix~\ref{app:selfhyper}).
The target is the codec latent of the glimpse actually taken after the move.

\vspace{-10pt}
\paragraph{Growing the predictor.}
Because the observer is trained only through the predictor, a predictor too
small to model the next glimpse would limit what the observer is pushed to
encode. We therefore grow the predictor during pretraining, in the spirit of
progressively grown generators~\citep{karras2018progressive}: training starts
from \(\phi_{4,256}\) (residual MLP depth \(4\), SelfHyper rank \(256\)) and
reaches \(\phi_{16,1280}\) in three function-preserving
morphs~\citep{chen2016net2net}, each starting from the function already
learned (Appendix~\ref{app:predictor-grow}). Validation flow-matching loss
falls after every step on all three observers (from \(1.127\) to \(1.060\) on
CCPL-L), although each step also adds training epochs, so the gain is not a
pure capacity effect.

\subsection{Pretraining trajectories on a mirrored image}
\label{sec:trajectories}

\paragraph{Random walks instead of fixed scans.}
During pretraining, moves come from a random walk rather than a fixed scan.
A fixed scan visits the same positions in the same order on every image, so the step index alone would tell the model where a glimpse lies and how large the image is; the model could exploit this positional bias instead of reading the move.
The random walk removes that shortcut. It starts at a uniformly random position, its pan step size is redrawn at every step from a log-uniform range spanning a factor of eight, and its zoom follows a log-scale Brownian motion (Appendix~\ref{app:ssl-details}).
Each move is therefore drawn independently of the image, and the predictor must use the move it is given.
The same randomness exposes the predictor to the wide range of continuous moves and scales that later queries use.

\vspace{-10pt}
\paragraph{Reflection instead of walls.}
An unbounded walk does not stay inside a finite image.
Clamping it at the image edges would pile glimpses up along the borders, and the clamp itself would reveal where the image ends.
We instead repeat each image endlessly as seamless mirror copies, so that every move is valid, the walk never meets a wall, and a glimpse that crosses an edge reads the mirrored content.
Pan is never clamped.
Scale needs bounds, so log-scale overshoot is reflected between a fine bound (one source pixel per glimpse pixel) and a coarse bound (the whole image in one glimpse; Appendix~\ref{app:ssl-details}).

\vspace{-10pt}
\paragraph{Images of any size.}
Each training image is randomly cropped, horizontally flipped, and resized so that its long side is drawn uniformly from \(256\) to \(1024\) pixels, keeping its aspect ratio.
Because every step costs one glimpse whatever the image size, and the model sees only relative moves, a single model trains on all of these sizes without resizing to a fixed grid; cost grows with the number of glimpses, \(T{=}1024\) per pretraining sequence.

\subsection{The frozen predictor as a spatial-query scorer}
\label{sec:scene-query}

Because pretraining feeds the predictor many different moves, a single
history feature \(h_t\) can answer many relative-move queries, each
predicting what the scene looks like at the queried pose from the observation
history alone.
After pretraining, we also freeze the observer and the predictor.
Given a history feature \(h\) at pose \(p\), a relative move to an
\emph{independently sampled} query pose \(q\) is encoded as in
Equation~\ref{eq:action}.
Starting from Gaussian noise, the predictor generates an estimate \(\bar z(h,p,q,\xi)\) of the latent glimpse at \(q\), where \(\xi\)
denotes the sampling noise.
For a set of query poses \(Q\), stratified with equal count per scale in
\(\{0.5,1,2,4\}\), the \emph{spatial-query error} compares the
predictions with the latents \(z(q)=E(\mathcal{G}(I,q))\) of the corresponding glimpses from the full image:
\vspace{-10pt}
\begin{equation}
    \mathcal{E}(h,p;Q,\xi)
    =
    \frac{1}{|Q|\,d_z}\sum_{q\in Q}
    \bigl\| \bar z(h,p,q,\xi) - z(q) \bigr\|_2^2 .
    \label{eq:scene-error}
\end{equation}
We refer to the scene information retained in \(h\) as the model's
\emph{scene belief}. The spatial-query error measures how accurately this belief predicts glimpses at independently sampled poses.
We use the latent-space error to train the explorer
(Section~\ref{sec:explorer}) and report decoded pixel-space error
alongside it.

\subsection{Category-label-free explorer}
\label{sec:explorer}
We use the spatial-query error to train an explorer that chooses where to look next.
An episode has a budget of \(T=1024\) glimpses, including the initial one, on a \(256{\times}256\) crop starting at the image center.
The explorer steers the pretraining random walk rather than replacing it: it chooses every eighth move (landing at glimpses \(8,16,\dots,1024\)), and the random walk makes the rest.
The frozen observer reads every glimpse, and the episode ends with the terminal reward
\vspace{-5pt}
\begin{equation}
    R
    =
    -\frac{\mathcal{E}(h_T,p_T;Q,\xi)}{\bar{\mathcal{E}}^{\,\mathrm{rw}}_{T}},
    \label{eq:reward}
\end{equation}
where \(\bar{\mathcal{E}}^{\,\mathrm{rw}}_{T}\) is the mean error of the
pretraining random walk at the same budget on \(256\) fixed training images.

We train the explorer to maximize Equation~\ref{eq:reward} with REINFORCE~\citep{williams1992simple}, a leave-one-out baseline~\citep{ahmadian2024back}, and an entropy bonus.
The recurrent policy selects pan and log-zoom from the history feature \(h_t\), the displacement since its previous decision, and the remaining budget.
It sees neither the query targets, nor per-step feedback, nor the full image, which is used only to compute the reward.
Architecture, optimization, crop recipe, and move limits are in Appendix~\ref{app:reproducibility}.

\begin{figure*}[t]
    \centering
    \includegraphics[width=\textwidth]{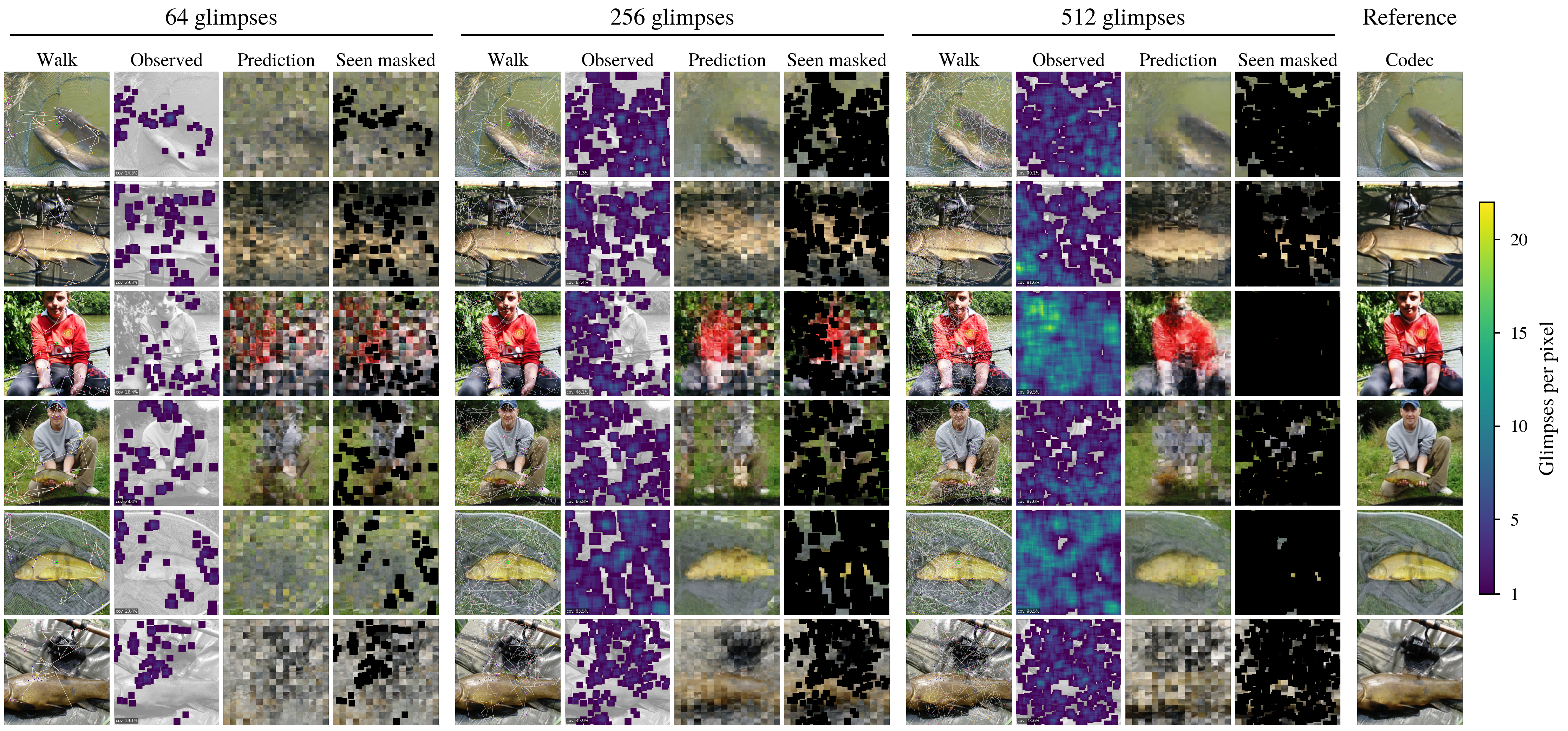}
    \caption{\textbf{Predictions of the frozen CCPL-L model after 64, 256, and 512 glimpses of one random walk.}
    For each length, \emph{Walk} shows the glimpse centers (colored from early to late, green ring at the start), \emph{Observed} shows how many glimpses covered each pixel (with the observed fraction), \emph{Prediction} tiles \(16{\times}16\) scale-\(1\) spatial-query predictions over the whole image, and \emph{Seen masked} blacks out the observed pixels. The three lengths are prefixes of the same walk. \emph{Codec} is the codec reconstruction of the image.}
    \label{fig:partial-history}
    \vspace{-10px}
\end{figure*}

\subsection{Frozen readout}
\label{sec:readout}

We freeze the codec, observer, predictor, and explorer policy for evaluation.
To evaluate scene prediction, we measure spatial-query error using a fresh
query set \(Q\) and prediction noise \(\xi\).
To evaluate recognition, we record the history features produced by each scan and fit linear classifiers on either the final feature \(h_T\) or the mean feature \(T^{-1}\sum_{t=1}^{T}h_t\).
Features are normalized beforehand, and each scanning method has its own classifier trained under an identical protocol.  Category labels are used to fit classifiers and to select the explorer checkpoint on a development split (Section~\ref{sec:protocol}).
For learned scans, features are extracted with actions sampled from the
policy under a fixed seed.

\section{Experiments}
\label{sec:experiments}

We evaluate the frozen model's spatial-query error
(Section~\ref{sec:query}), its behavior beyond the training length and image
size (Section~\ref{sec:variable-size}), and frozen-feature recognition under
different acquisition strategies (Section~\ref{sec:acquisition}).  Recognition compares
the learned scan, the matched random walk, and nine lattice scanning patterns at the same
\(1024\)-glimpse budget. Sections~\ref{sec:query} and~\ref{sec:variable-size}
evaluate the frozen CCPL-L model; Section~\ref{sec:acquisition} reports
recognition and matched terminal spatial-query error on CCPL-B and CCPL-L.

\subsection{Protocol}
\label{sec:protocol}

\paragraph{Pretraining.}
Pretraining uses ImageNet-1k~\citep{russakovsky2015imagenet}, \(1024\)-glimpse
sequences, \(16{\times}16\) glimpses, and a frozen image patch codec with \(128\)-D
latents. Image augmentation and the pretraining random walk follow
Section~\ref{sec:trajectories}; geometry and optimization are detailed in
Appendix~\ref{app:reproducibility}.
%We use one pretraining seed per observer.
Of the three sizes defined in Section~\ref{sec:observation}, the main text reports CCPL-B and CCPL-L. CCPL-S appears only in the appendix.

\vspace{-10pt}
\paragraph{Common recognition protocol.}
Each scanning pattern yields one \(1024\)-glimpse trajectory on a
\(256{\times}256\) crop.  Separate linear heads read its final and mean features under the same fitting recipe (Section~\ref{sec:readout}).
All nine lattice patterns are reported; their numerical settings and
coverage differences are given in Appendix~\ref{app:fixed-scans}.

\vspace{-10pt}
\paragraph{Matched acquisition comparison.}
Each comparison uses the same frozen codec, observer, and predictor, starts from the center of a reflected \(256{\times}256\) crop at \(s{=}1\), and uses \(T{=}1024\) glimpses.
The learned-scan and matched-random-walk episodes share all
prescribed random-walk increments at non-policy moves.
Thus, the comparison changes only the explorer's decisions at policy moves while holding the remaining stochastic walk process fixed.
Separate linear heads are fit on ImageNet train set and evaluated on validation set, using center crop.
Spatial-query error uses the same images, final features, and poses, with queries and generation noise paired by image.
Explorer checkpoints are selected by development final-feature top-1 (cycle \(900\) for CCPL-B and \(1200\) for CCPL-L) before official validation (Appendix~\ref{app:reconstruction-status}). 
%Category labels enter only at checkpoint selection and linear head fitting.
%Both arms use bfloat16, with blocks of \(4\) (CCPL-B) or \(64\) (CCPL-L).  Appendix~\ref{app:reproducibility} gives development splits, head fitting and extraction settings.
%We use one pretraining and one explorer seed per observer.  Paired \(95\%\) image-bootstrap intervals use \(10{,}000\) resamples and quantify variation over evaluation images

\begin{table}[t]
    \centering
    \footnotesize
    \setlength{\tabcolsep}{0pt}
    \begin{tabular*}{\linewidth}{@{\extracolsep{\fill}}lrrrr}
        \toprule
        & \multicolumn{3}{c}{Spatial-query MSE \(\downarrow\)} & \\
        \cmidrule(lr){2-4}
        Condition & Latent & Pixel & Unobs. & \(N_q\) \\
        \midrule
        \multicolumn{5}{l}{\emph{History length (all query scales)}} \\
        \(T{=}64\) & 0.995 & 0.059 & 0.067 & 3748 \\
        \(T{=}128\) & 0.952 & 0.050 & 0.062 & 3748 \\
        \(T{=}256\) & 0.902 & 0.040 & 0.058 & 3748 \\
        \(T{=}512\) & \underline{0.844} & \underline{0.032} & \underline{0.057} & 3748 \\
        \(T{=}1024\) & \textbf{0.804} & \textbf{0.027} & \textbf{0.051} & 3748 \\
        \midrule
        \multicolumn{5}{l}{\emph{Conditioning controls}} \\
        Final-glimpse reset & 1.117 & 0.083 & 0.090 & 3748 \\
        Query-move shuffle (all) & 1.203 & 0.091 & 0.094 & 3748 \\
        Query-move shuffle (within scale) & 1.203 & 0.093 & 0.095 & 3748 \\
        \midrule
        \multicolumn{5}{l}{\emph{Fixed-feature scale sweep}} \\
        Query scale \(0.5\) & \textbf{0.555} & 0.029 & \textbf{0.047} & 2614 \\
        Query scale \(1\) & \underline{0.757} & \underline{0.027} & \underline{0.056} & 885 \\
        Query scale \(2\) & 0.895 & \textbf{0.025} & 0.072 & 202 \\
        Query scale \(4\) & 1.011 & 0.028 & 0.090 & 47 \\
        \bottomrule
    \end{tabular*}
    \caption{
        \textbf{Spatial-query MSE of the frozen CCPL-L model under
        prescribed random-walk histories.}
        History lengths \(T\) share prefixes, queries, and noise; controls and the scale sweep use \(T{=}1024\) and perturb or split the terminal readout. ``Unobs.'' is pixel MSE on
        query footprints with no source-pixel overlap with the full
        history, and \(N_q\) is the number of such queries. Details in Appendix~\ref{app:query-diagnostics}.
    }
    \label{tab:query}
    \vspace{-4mm}
\end{table}

\subsection{What can the frozen model predict from partial history?}
\label{sec:query}
Table~\ref{tab:query} evaluates the frozen CCPL-L model on prefixes of the same prescribed pretraining random walk on ImageNet validation set, using the \(256{\times}256\) center crops above. Each image has \(16\) queries at each scale \(\{0.5,1,2,4\}\), with query poses and generation noise shared across conditions. Predictions average two samples after eight Euler steps. Appendix~\ref{app:query-diagnostics} gives scoring and uncertainty details.

All-query pixel MSE decreases monotonically from \(0.059\) at \(64\) glimpses to \(0.027\) at \(1024\), while latent MSE falls from \(0.995\) to \(0.804\). %These are prefixes within the trained sequence length, not length extrapolation or separately trained explorers.
%The conditioning controls use the unchanged \(1024\)-glimpse endpoint.
Resetting memory and processing only the final glimpse raises pixel MSE to \(0.083\). Shuffling query-move conditioning while holding targets and noise fixed raises it to \(0.091\); shuffling only within each scale raises it to \(0.093\).
%All six paired latent/pixel difference intervals exclude zero (Appendix~\ref{app:query-diagnostics}).
Both controls indicate that the predictions depend on the accumulated history and on the query move.
Figure~\ref{fig:partial-history} shows whole-image predictions after \(64\), \(256\), and \(512\) glimpses for six images.
%, but are not retrained no-history or no-action baselines.
\begin{table}[t]
    \centering
    \footnotesize
    \setlength{\tabcolsep}{0pt}
    \begin{tabular*}{\linewidth}{@{\extracolsep{\fill}}lrrrc}
        \toprule
        Setting & Latent & Pixel & Cov. & \(\Delta\) latent \\
        \midrule
        \multicolumn{5}{l}{\emph{(a) History length, image 256}} \\
        \(T{=}1024\) & 0.806 & 0.027 & 97.9\% & -- \\
        \(T{=}2048\) & 0.802 & 0.026 & 99.9\% & \(-0.0033\) {\scriptsize [\(-0.0047\),\(-0.0019\)]} \\
        \(T{=}4096\) & 0.826 & 0.026 & 99.99\% & \(+0.0200\) {\scriptsize [\(+0.0185\),\(+0.0216\)]} \\
        \midrule
        \multicolumn{5}{l}{\emph{(b) Retention of an early region, image 256}} \\
        \(T{=}2048\), last & 1.054 & 0.075 & -- & -- \\
        \(T{=}2048\), full & 1.006 & 0.063 & -- & \(-0.0474\) {\scriptsize [\(-0.0483\),\(-0.0464\)]} \\
        \(T{=}4096\), last & 1.053 & 0.075 & -- & -- \\
        \(T{=}4096\), full & 1.042 & 0.071 & -- & \(-0.0114\) {\scriptsize [\(-0.0121\),\(-0.0107\)]} \\
        \midrule
        \multicolumn{5}{l}{\emph{(c) Image size, \(T{=}1024\)}} \\
        \(1024\) px & 0.731 & 0.082 & 16.1\% & -- \\
        \(1536\) px & 0.754 & 0.087 & 8.8\% & \(+0.0228\) {\scriptsize [\(+0.0225\),\(+0.0231\)]} \\
        \(2048\) px & 0.765 & 0.089 & 5.4\% & \(+0.0342\) {\scriptsize [\(+0.0338\),\(+0.0346\)]} \\
        \midrule
        \multicolumn{5}{l}{\emph{(d) Source resolution, image \(2048\), \(T{=}1024\), cov.\ 88.2\%}} \\
        \(256\) px & 1.150 & 0.048 & -- & -- \\
        \(512\) px & 1.167 & 0.049 & -- & \(+0.0170\) {\scriptsize [\(+0.0166\),\(+0.0175\)]} \\
        \(1024\) px & 1.173 & 0.048 & -- & \(+0.0230\) {\scriptsize [\(+0.0224\),\(+0.0236\)]} \\
        Native & 1.175 & 0.048 & -- & \(+0.0249\) {\scriptsize [\(+0.0242\),\(+0.0255\)]} \\
        \bottomrule
    \end{tabular*}
    \caption{
        \textbf{The frozen CCPL-L model beyond its training length and image size.}
        Spatial-query MSE under prescribed random walks.
        \(\Delta\) is the paired latent difference from the first row of each block, with its \(95\%\) image-bootstrap interval.
        (a)~Prefixes of one walk on ImageNet validation set center crops resized to \(256{\times}256\).
        (b)~\(256\) glimpses in a left region, then the walk stays in a right region; queries only in the left region. ``Full'' keeps the whole history; ``last'' restarts the observer for the final \(1024\) glimpses.
        (c)~Resized to \(1024\), \(1536\) and \(2048\) pixels, \(1024\) glimpses. Glimpses start at scale \(1\), so coverage falls as the image grows.
        (d)~DIV2K and Flickr2K photos downsampled to each source resolution and resized to \(2048{\times}2048\). The walk and the queries are scaled by \(8\), so their layout matches a \(256\)-pixel image; this gives the higher coverage.
        Block (a) is a separate run from Table~\ref{tab:query}.
    }
    \label{tab:variable-size}
    \vspace{-10pt}
\end{table}

On query footprints that do not overlap the observation history, pixel MSE also falls from \(0.067\) to \(0.051\) across the same history lengths.
This subset is small: \(3{,}748\) queries across \(2{,}598\) images, out
of \(3.2\) million queries overall. Only \(47\) queries from \(36\) images
remain at scale \(4\).
The scale sweep reuses one final feature per image; only its targets change
with scale.
Appendix Figure~\ref{fig:scene-belief} shows the same kind of multiscale readout from the CCPL-L explorer after \(1024\) glimpses, with the ground-truth image as the reference row.

\subsection{Beyond the training length and image size}
\label{sec:variable-size}

\begin{table*}[t]
    \centering
    \footnotesize
    \setlength{\tabcolsep}{0pt} % 기본 여백을 0으로 두고 아래에서 자동 분배
    \begin{tabular*}{\textwidth}{@{\extracolsep{\fill}}lrrrrrrrrrrr}
        \toprule
        & \multicolumn{4}{c}{CCPL-B} & \multicolumn{7}{c}{CCPL-L} \\
        \cmidrule(lr){2-5}\cmidrule(lr){6-12}
        & \multicolumn{2}{c}{Linear \(\uparrow\)} & \multicolumn{2}{c}{MSE \(\downarrow\)}
        & \multicolumn{3}{c}{Linear \(\uparrow\)} & \multicolumn{2}{c}{Two-layer \(\uparrow\)} & \multicolumn{2}{c}{MSE \(\downarrow\)} \\
        \cmidrule(lr){2-3}\cmidrule(lr){4-5}\cmidrule(lr){6-8}\cmidrule(lr){9-10}\cmidrule(lr){11-12}
        Scan & Final & Mean & Latent & Pixel & Final & Mean & Concat & Final & Mean & Latent & Pixel \\
        \midrule
        Random walk & 16.5 & 26.7 & \underline{0.872} & \underline{0.035} & 18.3 & 26.3 & 26.7 & 27.1 & 37.7 & \underline{0.804} & \underline{0.027} \\
        Learned & 17.7 & 24.0 & \textbf{0.845} & \textbf{0.029} & 19.7 & 26.0 & 26.6 & 28.6 & 37.2 & \textbf{0.777} & \textbf{0.023} \\
        \midrule
        Shuffled grid \(\dagger\) & 18.2 & \textbf{29.6} & 0.910 & 0.040 & 20.4 & \textbf{29.2} & \underline{29.5} & \underline{30.3} & \textbf{39.9} & 0.926 & 0.042 \\
        Diagonal \(\dagger\) & 14.0 & 26.5 & 1.004 & 0.069 & 16.5 & 27.2 & 29.1 & 23.9 & 37.7 & 1.031 & 0.070 \\
        Spiral \(\dagger\) & \underline{22.5} & 25.9 & 0.989 & 0.061 & \textbf{22.6} & 25.3 & 28.8 & \textbf{32.6} & 34.9 & 0.963 & 0.048 \\
        Snake C \(\dagger\) & 16.2 & 27.3 & 0.978 & 0.064 & 18.4 & 27.4 & 29.3 & 26.0 & 37.0 & 0.998 & 0.060 \\
        Snake H \(\dagger\) & 16.9 & 26.9 & 0.994 & 0.067 & 20.4 & \underline{28.0} & \textbf{30.3} & 28.8 & \underline{38.1} & 1.025 & 0.069 \\
        Raster C \(\dagger\) & 15.9 & 25.9 & 0.986 & 0.066 & 18.3 & 27.0 & 28.8 & 26.1 & 36.7 & 1.004 & 0.063 \\
        Raster H \(\dagger\) & 16.2 & 26.0 & 1.005 & 0.071 & 18.3 & 26.3 & 28.9 & 26.6 & 36.2 & 1.018 & 0.069 \\
        Hilbert \(\dagger\) & 15.8 & 27.7 & 0.991 & 0.067 & 19.3 & 26.1 & 28.5 & 27.4 & 36.2 & 1.013 & 0.063 \\
        Golden \(\dagger\) & \textbf{23.7} & \underline{28.5} & 0.994 & 0.056 & \underline{20.8} & 27.9 & 29.2 & 29.9 & 37.8 & 1.018 & 0.061 \\
        \bottomrule
    \end{tabular*}
    \caption{
    \textbf{ImageNet top-1 (\%) and terminal spatial-query MSE at
    \(T{=}1024\) glimpses.}
    \(\dagger\) marks a lattice scan; bold and underline mark the best and second best per column.
    Two-layer and Concat (linear, final\,+\,mean) heads are tuned on held-out
    training images (Appendix~\ref{app:mlp-readout}). The learned scan has the lowest spatial-query MSE of all scans but not the highest top-1. Differences quoted in the text are computed before rounding.
    }
    \label{tab:acquisition}
    \vspace{-4mm}
\end{table*}

Because each glimpse costs the same and the image is reflected at its edges rather than bounded, the frozen model needs no change to run longer or on larger images. Table~\ref{tab:variable-size} applies the CCPL-L model, trained with \(1024\) glimpses on images with long sides of \(256\)--\(1024\) pixels, outside both ranges (protocol in Appendix~\ref{app:variable-size}).

\vspace{-10pt}
\paragraph{Length.}
At \(4096\) glimpses, four times the training length, pixel error stays below the \(1024\)-glimpse value, while latent error rises (Table~\ref{tab:variable-size}a).
A second test asks whether early glimpses survive a long history (Table~\ref{tab:variable-size}b): the walk first spends \(256\) glimpses in the left part of the image and then stays in the right part, and queries target only the left part. Keeping the full history lowers latent error at longer histories, relative to a state that has seen only the last \(1024\) glimpses. This is recall of observed content, and the benefit shrinks as the history grows.

\vspace{-10pt}
\paragraph{Image size.}
The same model runs on images as large as \(2048{\times}2048\) pixels, where latent error rises (Table~\ref{tab:variable-size}c). On \(3{,}520\) high-resolution DIV2K and Flickr2K photos~\citep{agustsson2017div2k,timofte2017ntire} rendered from four source resolutions, sharper sources do not lower the error relative to the \(256\)-pixel source (Table~\ref{tab:variable-size}d): the model handles higher resolution but does not use the extra detail.

\vspace{-10pt}
\paragraph{Recognition.}
Fresh linear heads fit on all ImageNet training images lose accuracy in both settings. Final-feature top-1 is \(18.3\%\) at the training setting (image \(256\), \(T{=}1024\)), \(16.0\%\) at \(4096\) glimpses and \(14.3\%\) on \(2048{\times}2048\) images. The model runs in both settings without failing, but its final feature carries less linearly decodable class information there, even at \(4096\) glimpses, where spatial-query error changes little.

\subsection{Frozen-feature recognition at a fixed observation budget}
\label{sec:acquisition}

Learned acquisition helps the final-feature readout but not the mean-feature
one (Table~\ref{tab:acquisition}).  With the observer frozen, explorers rewarded by spatial-query error raise
final-feature top-1 from \(16.5\%\) to \(17.7\%\) on CCPL-B and from
\(18.3\%\) to \(19.7\%\) on CCPL-L, gains of \(1.2\) and \(1.4\)
percentage points over each observer's matched random walk. The mean feature,
which the explorer's reward does not involve, falls by
\(2.7\) and \(0.3\) points; the latter's \(95\%\) interval includes zero.
A two-layer head on the same CCPL-L features keeps the final-feature gain and
raises both readouts by roughly \(9\) to \(11\) points, so linear probes
understate the class information in CCPL features (Appendix~\ref{app:mlp-readout}).

\vspace{-10pt}
\paragraph{Lattice scans are stronger baselines.}
The lattice scans (Appendix~\ref{app:fixed-scans}) hold scale fixed on a regular
lattice and serve as practical budget-matched baselines. On CCPL-L, Spiral scanning reaches \(22.6\%\) final-feature top-1 and the
Shuffled grid \(29.2\%\) mean-feature top-1, \(2.9\) and \(3.2\) points
above the learned scan; on CCPL-B, Golden, the golden-ratio scan of
MambaEye~\citep{choi2026mambaeye}, gives the highest final-feature accuracy,
\(23.7\%\). A gain over the matched random walk, therefore, does not establish
that learning selects the best scan.

\vspace{-10pt}
\paragraph{Averaging several walks.}
A single walk's final feature depends on where that walk happens to end. We
therefore also average the frozen features of \(k\) independent walks per image,
in training and validation alike, and give the explorer the same \(k\) runs of its
stochastic policy (Appendix~\ref{app:multiwalk}).
With one walk, the explorer leads on the final feature by \(1.0\) point; with eight, the random walk leads by \(2.3\) points
 on the final feature and \(1.6\) points on the mean feature (Table~\ref{tab:multiwalk}), and
two-layer heads show the same reversal. The explorer's recognition advantage is
therefore limited to the final feature of a single walk.

\begin{table}[H]
    \centering
    \footnotesize
    \setlength{\tabcolsep}{0pt}
    \begin{tabular*}{\linewidth}{@{\extracolsep{\fill}}rrrrrrrrr}
        \toprule
        & \multicolumn{4}{c}{Linear} & \multicolumn{4}{c}{Two-layer} \\
        \cmidrule(lr){2-5}\cmidrule(lr){6-9}
        & \multicolumn{2}{c}{Final} & \multicolumn{2}{c}{Mean} & \multicolumn{2}{c}{Final} & \multicolumn{2}{c}{Mean} \\
        \cmidrule(lr){2-3}\cmidrule(lr){4-5}\cmidrule(lr){6-7}\cmidrule(lr){8-9}
        \(k\) & W & E & W & E & W & E & W & E \\
        \midrule
        1 & 18.4 & \textbf{19.4} & \textbf{26.5} & 25.6 & 26.2 & \textbf{27.3} & \textbf{39.5} & 38.1 \\
        2 & \textbf{21.6} & 21.3 & \textbf{28.3} & 27.2 & \textbf{30.7} & 30.0 & \textbf{41.6} & 39.6 \\
        4 & \textbf{24.3} & 22.5 & \textbf{29.9} & 28.5 & \textbf{34.9} & 32.5 & \textbf{42.9} & 40.3 \\
        8 & \textbf{25.6} & 23.3 & \textbf{31.2} & 29.6 & \textbf{37.7} & 34.6 & \textbf{43.5} & 41.0 \\
        \bottomrule
    \end{tabular*}
    \caption{\textbf{ImageNet top-1 (\%) with features averaged over \(k\) walks per image.}
    CCPL-L observer, \(1024\) glimpses per walk, final explorer checkpoint
    (cycle \(1800\)); both scans receive \(k\) walks, and features are averaged in
    training and validation alike. Two-layer heads use a wider, separately tuned setting (Appendix~\ref{app:multiwalk}), not that of Table~\ref{tab:acquisition}. W: random walk; E: explorer. Paired differences
    and intervals are in Appendix~\ref{app:multiwalk}.}
    \label{tab:multiwalk}
    \vspace{-4mm}
\end{table}

\begin{figure*}[t]
    \centering
    \includegraphics[width=\textwidth]{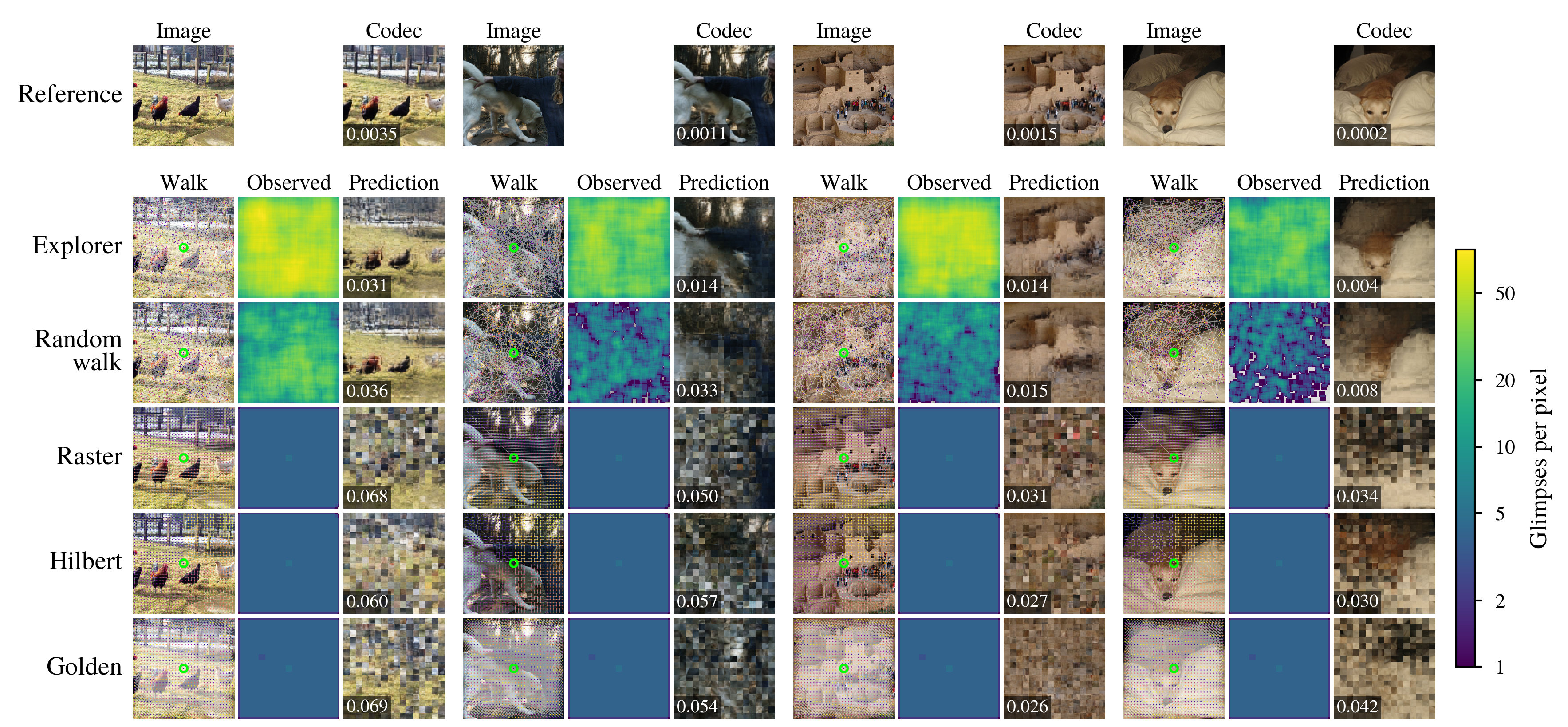}
    \caption{\textbf{Spatial-query predictions of the frozen CCPL-L model after 1024 glimpses under five scans.}
    The top row shows each image and its codec reconstruction; each further row is one scan. For each image, \emph{Walk} shows the glimpse centers (colored from early to late, green ring at the start), \emph{Observed} shows how many glimpses covered each pixel (log scale, shared by the whole figure), and \emph{Prediction} tiles \(16{\times}16\) scale-\(1\) spatial-query predictions from the final feature, with its pixel MSE in the corner (the codec panel shows the codec's MSE). Queries and generation noise are shared across scans. The four images are chosen from ImageNet validation set.}
    \label{fig:mosaics}
    \vspace{-4mm}
    
\end{figure*}

\vspace{-10pt}
\paragraph{Spatial-query error and evaluation cost.}
On the same validation images, learned scanning lowers terminal
latent spatial-query MSE from \(0.872\) to \(0.845\) on CCPL-B and from \(0.804\) to
\(0.777\) on CCPL-L, and pixel spatial-query MSE from \(0.035\) to \(0.029\) and
from \(0.027\) to \(0.023\), relative to matched random walks
(Appendix~\ref{app:reconstruction-status}).
Figure~\ref{fig:mosaics} shows qualitative predictions under several scans.
The explorer also lowers latent spatial-query MSE when it steers the Shuffled grid or Spiral instead of the random walk, by \(1.6\%\) and \(6.2\%\) (additional evaluation results with the cycle-\(1800\) checkpoint are in Appendix~\ref{app:explorer-base-scans}).
Every lattice scan has higher
spatial-query error than its random-walk reference, although several
recognize better under both heads, so spatial-query error and recognition rank
scans differently and the divergence is not an artifact of the linear readout
(Appendix~\ref{app:reconstruction-status}).
The learned scan's observation step is about \(9\) to \(11\) times slower than
the random walk's, because the policy runs every eight glimpses
(Appendix Table~\ref{tab:efficiency}).

%These results evaluate reconstruction-reward scanning as an application of CCPL. The contribution of image-dependent feedback and the choice of RL recipe remain unisolated.

% The figure is placed before this point; allowing the conclusion to follow
% avoids leaving the remainder of the final experiments page empty.

\section{Conclusion, limitations, and future work}
\label{sec:conclusion}
\label{sec:limitations}

CCPL learns visual representations by predicting continuous glimpse latents from local-glimpse histories, conditioned on relative moves. This makes the frozen model spatially queryable and allows its spatial-query error to serve as a category-label-free reward for a separate explorer.
Across our settings, learned scans reduce spatial-query error and can improve final-feature recognition over matched random walks.
%With the explorer, a single final feature answers queries across an eightfold range of scales: its predictions keep the scene layout and objects at everyquery scale from \(0.5\) to \(4\) (Figure~\ref{fig:scene-belief}), and learned scans lower pixel query error at every scale relative to matched random walks (Table~\ref{tab:recon-scales}).
However, the rankings of scans differ for spatial-query error and recognition, showing that lower spatial-query error does not by itself imply better recognition.
%as a prescribed random-walk history grows and rises when memory or query-move conditioning is perturbed (Section~\ref{sec:query}). Using terminal query error from \(h_B\) as reward, learned scans reduce latent/pixel MSE and raise final-feature top-1 over matched random walks (Section~\ref{sec:acquisition}).
%by \(3.06/16.63\%\) on CCPL-B and \(3.35/16.63\%\) on CCPL-L.
%by \(1.18\) and \(1.34\) percentage points
%Mean-feature accuracy falls, but neither intermediate features nor their average enter the reward. Recognition-leading lattice scans reverse the ranking, with higher terminal query MSE than same-regime random walks.

Direct query diagnostics cover one CCPL configuration; cross-objective comparisons and controlled pretraining ablations remain unmeasured.
Explorer training is privileged: full images supply the query targets, and development labels select the explorer checkpoint, although they do not enter the reward.

We also do not systematically vary pretraining duration or explorer training budget, so gains from additional optimization remain unmeasured. Although scans are matched by glimpse budget, they differ in coverage and movement geometry. Our acquisition comparisons therefore do not isolate scan ordering alone.

CCPL is not tied to still images. Because the predictor answers queries at
arbitrary relative poses, adding a temporal offset to the move would extend the
interface to video, where the scene changes between glimpses; a camera
whose pan and zoom are physical actions would let the explorer act on a real
sensor. The predictor is also a conditional generator of continuous latents:
run along a chosen scan from a short history, it could generate images glimpse
by glimpse, in any order and at any scale, in the spirit of continuous-token
autoregressive generation~\citep{li2024mar}. Finally, letting the explorer
choose every move, or rewarding the readout that is evaluated, would test how
far learned acquisition can go beyond steering a random walk.

{
    \small
    \bibliographystyle{ieeenat_fullname}
    \bibliography{references}
}

\clearpage
\setcounter{page}{1}
\appendix
\maketitlesupplementary
\section{Reproducibility checklist}
\label{app:reproducibility}

\paragraph{Reproducibility statement.}
This section lists the code, data, training, and evaluation artifacts required
to reproduce every reported result. Source code and configuration files will
be released as open source.

\begin{itemize}
    \item Code: the explorer, the full-ImageNet probe, the query-capability
    evaluation, and the efficiency measurement.
    \item Dataset source, split, licenses, and preprocessing: ImageNet-1k
    ImageFolder layout. Oxford 102 Flowers is the transfer evaluation in
    Appendix~\ref{app:flowers}; every component stays frozen and only the
    linear heads are refit.
    \item SSL trajectories: a pretraining random walk on the image mirrored at its
    edges: planar pan whose step scale is drawn log-uniformly at every step, plus
    log-scale Brownian motion with episode quadratic variation \(Q{=}1.023\),
    reflected at the physical scale bounds
    (Section~\ref{sec:observation}).  Each image is randomly cropped (area
    \([0.6,1]\), aspect \([3/4,4/3]\)), horizontally flipped with probability
    \(0.5\), and resized with its aspect ratio kept so that its long side is
    drawn uniformly from \(256\) to \(1024\) pixels; each sequence has
    \(1024\) glimpses.
    \item Latent codec: frozen convolutional patch VAE, \(128\)-D deterministic
    mean latents. Architecture, data, optimizer, loss, and the completed run
    are in Appendix~\ref{app:codec}.
    \item Observers: Gated DeltaNet-2 CCPL-S, CCPL-B and CCPL-L (width/depth \(256/6\), \(512/12\), \(1024/24\)), each grown
    to \(\phi_{16,1280}\).  The acquisition comparisons use the final
    CCPL-B and CCPL-L checkpoints.
    \item Predictors: grown in three function-preserving steps, \(\phi_{4,256}\rightarrow\phi_{8,512}\rightarrow
    \phi_{12,1024}\rightarrow\phi_{16,1280}\)
    (Appendix~\ref{app:predictor-grow}).
    \item Explorer: image \(256{\times}256\), patch \(16\), start at the image center with
    \(s{=}1\); pan unclamped, samples past the image edge read from the mirrored
    image, scale bounds and reflection inherited from pretraining.
    Budget \(T{=}1024\) glimpses.  Learned moves land at glimpses
    \(8,16,\dots,1024\) (\(128\) decisions), \(\tanh\)-bounded to at most
    \(4\) glimpse widths of pan and \(0.35\) of log-scale change;
    the other moves are unclipped increments of the pretraining random walk
    (log-uniform pan scale, log-scale Brownian motion over the full episode).
    Non-policy random-walk segments are observed in blocks of \(4\) (CCPL-B) or \(64\)
    (CCPL-L) glimpses, checked against serial recurrence.  Training crops are
    random resized crops (area \([0.6,1]\), aspect \([3/4,4/3]\)) with
    horizontal flips.  Validation and feature extraction use a deterministic resize and center crop.  Terminal reward only: latent spatial-query MSE over \(16\)
    jittered-grid queries per scale in \(\{0.5,1,2,4\}\), the mean of two
    samples after \(8\) Euler steps from noise, never decoded, divided by the
    pretraining random walk's mean error on \(256\) center-cropped training images,
    computed before training.  Policy: two-layer Gated DeltaNet-2 trunk (width
    \(256\), four heads), \(\tanh\)-squashed Gaussian head with learned standard
    deviation (initially \(0.5\)); input \(\mathrm{LayerNorm}(h_t)\),
    displacement since the previous decision (translation in that decision's
    glimpse widths), remaining-budget fraction.
    REINFORCE~\citep{williams1992simple} with a leave-one-out
    baseline~\citep{ahmadian2024back} over two rollouts per image that share
    crop, walk increments, queries and noise; advantages standardized over the
    global batch; loss averaged over the \(128\) learned actions; entropy
    coefficient \(0.01\); no critic.  Adam, learning rate \(10^{-4}\),
    \(\epsilon{=}10^{-5}\), gradient-norm clip \(1.0\); one update per cycle of
    \(64\) images (\(128\) rollouts), \(1800\) cycles, bfloat16.  Checkpoints
    every \(100\) cycles.
    \item Optimization: SSL global batch \(1024\), bf16-mixed, AdamW
    peak learning rate \(3\times10^{-4}\)~\citep{loshchilov2019adamw};
    \(\beta_1{=}0.9\), \(\beta_2{=}0.999\), \(\epsilon{=}10^{-8}\),
    weight decay \(0.05\) with normalization and bias parameters exempt;
    gradient-norm clip \(1.0\).  Growth schedules and accumulation are in
    Appendix~\ref{app:predictor-grow}.
    \item Explorer training time is reported in Appendix~\ref{app:explorer-development}.
    Evaluation latency and peak device memory are in Table~\ref{tab:efficiency}.
    \item Seeds, checkpoint selection, and uncertainty: one SSL seed and one
    explorer seed per observer.  Explorer checkpoints are probed every \(300\)
    cycles on a development split (\(5\) training images per class, held out
    from explorer training; heads fit on \(50\) others per class); the one with
    the highest final-feature top-1 is evaluated---cycle \(900\) for CCPL-B and
    \(1200\) for CCPL-L---and was fixed before validation was scored. The
    FP32 explorer results (multi-walk averaging, other base scans and the content
    test) use the final checkpoint, cycle \(1800\), instead, so no category label
    enters their checkpoint choice; the content test also reports cycle \(1200\).  Paired
    \(95\%\) image-bootstrap intervals use \(10{,}000\) resamples (seed \(17\));
    they cover evaluation images, not training seeds.
    \item Nonlinear readout: on the cached CCPL-L features only, a two-layer
    head (linear, GELU, dropout, linear; hidden width \(2048\)) and a linear
    head on the concatenated final and mean features. Hyperparameters are
    chosen on \(51{,}247\) held-out training images of the random-walk arm and
    then shared across scans (Appendix~\ref{app:mlp-readout}).
    \item Evaluation: acquisition heads are fit on all \(1{,}281{,}167\) ImageNet-1k
    training images and scored on the \(50{,}000\) validation images, each
    resized to short side \(293\) and center-cropped to \(256\); final and mean
    features from one \(1024\)-glimpse pass; per-vector LayerNorm, then
    training-set standardization; AdamW, learning rate \(0.03\), weight decay
    \(10^{-4}\), batch \(8192\), \(100\) epochs, step decay \(\times0.1\) at
    epochs \(60\) and \(80\), final epoch scored once.  Learned scans sample
    actions under recorded seeds with a fixed extraction batch layout, since a
    closed-loop scan is sensitive to batch composition at rounding level.
    Spatial-query error uses the same validation images and each scan's cached final
    feature and pose, with the reward's query design and paired noise.
\end{itemize}

\section{Evidence scope}
\label{app:claims}

Table~\ref{tab:claims} separates completed measurements from open questions.
Recognition results do not by themselves establish spatial-query gains,
content-dependent acquisition, or policy transfer.

\paragraph{Comparison scope.}
An \emph{acquisition effect} compares scanning strategies within the same frozen CCPL model at matched image size and budget. An isolated \emph{objective effect} would require retraining alternative objectives under controlled architectures and observations, which we do not conduct in this work.
External SSL systems are not benchmarked here, and published accuracies under other protocols are not matched baselines.

\paragraph{Display precision.}
Accuracies and effect estimates are displayed to two decimal places, and latent and pixel spatial-query MSEs to three and four. In the main-text Tables~\ref{tab:query}--\ref{tab:multiwalk}, accuracies use one decimal and both MSEs use three (paired MSE differences in Table~\ref{tab:variable-size} keep four); the accuracies quoted with them in Section~\ref{sec:acquisition} match, and the differences quoted there are one-decimal differences of the displayed values. The appendix reports differences and relative changes computed before display rounding (for example \(+1.34\) and \(-0.36\) points for CCPL-L in Table~\ref{tab:paired-effects}).

\begin{table*}[t]
\centering
\caption{Scope of the available evidence. Missing measurements do not count as
negative results; spatial-query error and recognition are evaluated separately.}
\label{tab:claims}
\begin{tabular}{p{0.22\linewidth}p{0.14\linewidth}p{0.54\linewidth}}
\toprule
Analysis & Status & Evidence and boundary \\
\midrule
Acquisition recognition & Measured & The learned scan, matched random walk,
and all nine lattice scans at \(T{=}1024\)
(Table~\ref{tab:acquisition}). Final-feature gains over
matched random walks accompany mean-feature losses; stronger lattice scans remain.
A two-layer readout on the same CCPL-L features leaves that pattern in place
(Appendix~\ref{app:mlp-readout}). \\
Checkpoint selection & Documented & Development-split selection and training
cost (Appendix~\ref{app:explorer-development}); selection precedes
official-validation scoring. \\
Matched spatial-query error & Measured & Lower latent/pixel terminal spatial-query MSE
than matched random walks on both CCPL models, with paired image intervals
(Appendix~\ref{app:reconstruction-status}). \\
Direct query tests & Measured & CCPL-L history prefixes, scale sweep,
memory reset and two query-move shuffle controls (Table~\ref{tab:query});
fully unobserved footprints form a small subset. \\
Length and image size & Measured & Spatial-query error, retention and linear recognition at
\(4096\) glimpses and up to \(2048{\times}2048\) pixels (Table~\ref{tab:variable-size});
recognition from the final feature drops in both settings. \\
Other base scans & Measured & The final explorer lowers spatial-query error on the random
walk, Shuffled grid and Spiral; its recognition effect changes sign
(Appendix~\ref{app:explorer-base-scans}). \\
Multi-walk averaging & Measured & Features averaged over \(1\)--\(8\) walks; the
explorer's single-walk final-feature gain reverses (Table~\ref{tab:multiwalk},
Appendix~\ref{app:multiwalk}). \\
Random initialization & Measured & CCPL-L observer re-initialized at random, same walk and linear recipe: pretraining adds about \(16\) final-feature and \(20\) mean-feature points (Appendix~\ref{app:random-init}). \\
Content dependence & Measured on a sample & \(4{,}096\) validation images; weak
dependence on content, no image-adaptive acquisition shown
(Appendix~\ref{app:explorer-content}). \\
\bottomrule
\end{tabular}
\end{table*}

\FloatBarrier

\section{Frozen image patch codec}
\label{app:codec}

The three recorded pretraining configurations specify the same convolutional
patch-VAE artifact. Its encoder takes an RGB \(16\times16\) glimpse and uses
three convolution/GELU stages with output channels \(64,128,256\), kernel
sizes \(2,2,1\), and strides \(2,2,1\), respectively, with no convolutional
padding. The resulting \(256\times4\times4\) feature is flattened and
projected from \(4096\) to \(512\) channels, refined by two SelfHyper blocks
of width and rank \(512\), and projected to \(256\) outputs. The frozen
encoder uses the first \(128\) outputs, the posterior mean \(\mu(x)\).
SelfHyper is defined in Appendix~\ref{app:selfhyper}. Padding-free codec
convolutions are separate from the reflective image boundary used to extract
glimpses.

The decoder maps \(128\) latent channels to \(512\), applies two further
SelfHyper blocks, and projects to \(4096\) channels. After reshaping to
\(256\times4\times4\), two transposed convolutions with kernel and stride
\(2\) produce \(128\times8\times8\) and \(64\times16\times16\) features,
each followed by GELU. A \(1\times1\) convolution produces RGB values,
followed by \((1+\tanh(\cdot))/2\). The codec applies one global latent
scale, rather than per-channel standardization, as in
Equation~\ref{eq:codec-scale}:
\begin{equation}
\begin{gathered}
    E(x)=\mu(x)/c,\qquad D(z)=D_{\mathrm{VAE}}(cz),\\
    c=0.7959760427474976.
\end{gathered}
    \label{eq:codec-scale}
\end{equation}
CCPL uses these deterministic mean encodings, without posterior sampling.
Encoder and decoder parameters are frozen throughout observer/predictor
pretraining, explorer training, and evaluation.

The corresponding codec training run completed \(60\) epochs (numbered
\(0\)--\(59\)) and \(4{,}500\) optimizer steps, with \(75\) steps per epoch on
eight GPUs. Its configuration records a per-worker batch of \(16{,}384\)
(effective batch \(131{,}072\)), peak learning rate \(0.005\),
KL weight \(\beta=0.001\), and a warmup over the first \(20\%\) of training.
The logged learning rate rose to \(0.005\) at epoch \(11\) and decayed to
zero at epoch \(59\). The run logged reconstruction MSE and KL separately;
at the last epoch these were \(0.00194\) and \(0.945\), respectively.
The saved checkpoint was selected by the run's best logged held-out PSNR,
\(30.73\) dB at epoch \(30\); the last-epoch held-out value was
\(30.71\) dB. These are codec-run diagnostics, distinct from the
spatial-query MSE measurements in Table~\ref{tab:acquisition}.

Training patches are ROI-aligned \(16\times16\) samples from ImageNet-1k
train, and the held-out PSNR is computed on sampled patches from the
ImageNet-1k validation set. The optimizer is AdamW. The objective is
reconstruction MSE plus \(\beta\,\mathrm{KL}\), with
\(\beta=0.001\). The KL term is a mean over the \(128\) latent
channels. This offline codec stage is separate from the \(208\)-epoch CCPL
schedule in Appendix~\ref{app:predictor-grow}.

\section{Conditioning and query generation}
\label{app:architecture}
The observer concatenates the glimpse latent and executed-move embedding
\([z_t;e(a_t)]\), then applies a Linear/SiLU projection before its recurrent
layers.  The predictor instead combines \(\mathrm{LN}(h_t)\), the planned-move
embedding and flow time through SelfHyper conditioning, which is injected
into a separate noisy-latent denoiser stream.  The clean prediction target
never enters the observer's memories.

Query generation holds the history feature fixed and integrates the frozen
predictor from Gaussian noise, conditioned on the relative query move.
The explorer reward compares predicted and target latents directly; the
frozen codec decoder is used for pixel-space evaluation and visualization.
%Privileged query targets never reach the policy.

\subsection{SelfHyper implementation}
\label{app:selfhyper}

SelfHyper is an input-conditioned multiplicative refinement used in both
the codec and the predictor. For a column vector \(u\in\mathbb{R}^{D}\),
its shared algebraic form is
\begin{equation}
    Q(u)=U\bigl[g(u)\odot(V^{\top}u)\bigr]+b(u),
    \qquad U,V\in\mathbb{R}^{D\times r}.
    \label{eq:selfhyper-product}
\end{equation}
In Equation~\ref{eq:selfhyper-product}, \(g:\mathbb{R}^{D}\to\mathbb{R}^{r}\)
and \(b:\mathbb{R}^{D}\to\mathbb{R}^{D}\) are separate two-layer MLPs with
GELU and hidden width \(r\). The gate and projected input interact by
elementwise multiplication. The nonlinear gate means this is not simply a
quadratic polynomial. The codec and predictor use separate parameters and
different residual and normalization wrappers around this operation.

Each codec block computes
\(\mathrm{LN}_{\mathrm{out}}[x+\gamma\odot Q(\mathrm{LN}_{\mathrm{in}}(x))]\),
with \(D=r=512\). The channelwise gain \(\gamma\) is initialized to zero;
the block still applies its output LayerNorm at initialization and therefore
is not an exact identity map.

In each predictor residual block, the conditioning vector is
\(m_0=[\mathrm{LN}(h_t);e(a_{t+1});e_\tau(\tau)]\).
The movement embedding has \(384\) channels and the time embedding has
\(128\); the latter is a sinusoidal embedding followed by a two-layer
Linear/SiLU/Linear network. Thus \(m_0\) has \(768\), \(1024\), or
\(1536\) channels for the three observer widths. No additional projection
changes this conditioning width. There are three successive SelfHyper
refinements per residual block. The first computes
\begin{equation}
\begin{aligned}
    m_1&=\rho(m_0)\,
    \mathrm{LN}_{\mathrm{out}}\!\left[m_0+Q(\mathrm{LN}_{\mathrm{in}}(m_0))\right],\\
    \rho(m)&=\max\!\left(\sqrt{\frac{1}{D}\sum_i m_i^2},10^{-6}\right).
\end{aligned}
    \label{eq:selfhyper-conditioning}
\end{equation}
The next two refinements follow Equation~\ref{eq:selfhyper-conditioning},
but multiply the \(Q\) term by a learned channelwise gain initialized to
zero. Each restores the RMS of its own input after LayerNorm. Parameters
are separate across refinements and across predictor blocks. The
conditioning rank \(r\) is the second index in \(\phi_{d,r}\); its growth
from \(256\) to \(1280\) is specified in Appendix~\ref{app:predictor-grow}.

The refined condition \(m_3\) modulates a separate denoising stream of
width \(1024\). After time-dependent shift and scale of its normalized
activation \(v\), the block forms
\(\delta=U_o[g_o(m_3)\odot(V_o^\top v)]+b_o(m_3)\).
Here the operator rank is \(512\), and both condition-to-operator MLPs have
hidden width \(256\); these are distinct from the conditioning rank \(r\).
RMSNorm and a learned channelwise gain initialized to one normalize
\(\delta\), which is added to \(v\) through a sigmoid time gate. A
GELU feed-forward network with hidden width \(2048\) then supplies a residual
update with a
zero-initialized time-dependent output gate.

Each block also applies a SelfHyper update directly to the denoising
stream: \(x\leftarrow x+\gamma_x\odot\mathrm{RMSNorm}[Q_x(\mathrm{LN}(x))]\),
using width \(1024\), rank and MLP hidden width \(256\), and zero-initialized
\(\gamma_x\). This residual sublayer is an exact identity at initialization.
Multiplicative SelfHyper and operator products are evaluated in float32
under mixed-precision training. Final normalization, time modulation, and
a linear projection produce the \(128\)-channel velocity prediction.
%These details specify the implemented predictor; its component choices have not been independently ablated.

\section{SSL geometry and memory details}
\label{app:ssl-details}

\subsection{SSL scale-walk geometry}
Pretraining trajectories follow one random-walk family. Planar pan draws its
step scale log-uniformly at every step,
\(\sigma\sim\mathrm{LogUniform}(0.5,4)\) relative to the base spatial factor.
Zoom is a log-scale Brownian motion at \emph{fixed episode quadratic
variation}, so sequence length is a discretization of a fixed physical zoom
experiment rather than extra diffusion time.  Let \(q=\log s\).  Combined
pan-and-zoom steps give every token the scale increment of
Equation~\ref{eq:scale-bm},
\begin{equation}
    \Delta q_k \sim \mathcal{N}\!\bigl(0,\, Q/(T-1)\bigr).
    \label{eq:scale-bm}
\end{equation}
We set \(Q{=}1.023\), the quadratic variation \(p_{\mathrm{zoom}}(T-1)\sigma^2\)
of an earlier schedule that zooms by \(\sigma{=}0.1\) with probability
\(p{=}0.1\) per step over \(T{=}1024\) steps. The value fixes how far the scale
wanders over one episode; it does not target a preferred range of scales.  The scale bounds come from
the image after cropping and resizing, not from a hand-set interval such as
\([0.5,4]\).  Writing \(\mathrm{content}\) and
\(\mathrm{src}\) for the short sides of the fitted rectangle and the native
image,
\begin{equation}
    s_{\min}
    =
    \max\bigl(1/P,\; \mathrm{content}/\mathrm{src}\bigr),
    \qquad
    s_{\max}
    =
    \mathrm{content}/P.
    \label{eq:scale-walls}
\end{equation}
The fine bound is one native source pixel per glimpse pixel, never below
\(1/P\); the coarse bound fits the whole resized image into one glimpse.  A step
that crosses a bound is reflected back, not clipped onto it.  A walk may start
from any scale, for example one drawn from \([0.5,4]\), and is then kept within
the bounds of Equation~\ref{eq:scale-walls} by the same reflection.  An embedding \(e(a_t)\) expands the raw
three-vector into a sinusoidal feature used by both the encoder and the
predictor. % ``Continuous'' in CCPL therefore refers to the action variables, not to continuous time.

\subsection{Flow solver and noise schedule}
In every pretraining run the interpolation time is drawn from a logit-normal with
location \(0.6\) and unit scale, \(\tau=\sigma(0.6+\varepsilon)\) with
\(\varepsilon\sim\mathcal{N}(0,1)\), placing more mass on high-noise
interpolants than a uniform draw on \((0,1)\).  Query generation integrates
the learned velocity with 8 Euler steps from \(\tau{=}1\) to \(\tau{=}0\),
and averages two latent samples before the latent error of
Equation~\ref{eq:scene-error} is taken.  Pixel evaluation instead decodes
each sample, clips it to \([0,1]\), and averages the decoded samples before
comparison with the extracted query pixels.  %Decoding the mean latent is not the implemented pixel readout.

\subsection{Recurrent memory update}
The Gated DeltaNet-2 update at layer \(\ell\) \emph{decouples} erase from
write:
\begin{equation}
    S_t^{(\ell)}
    =
    \bigl(I - k_t (b_t \odot k_t)^{\top}\bigr)
    \,\mathrm{Diag}\!\bigl(\exp(g_t)\bigr)\,
    S_{t-1}^{(\ell)}
    +
    k_t (w_t \odot v_t)^{\top}.
    \label{eq:gdn2}
\end{equation}
Here \(b_t\) is a channel-wise erase gate on the key axis, \(w_t\) is a
channel-wise write gate on the value axis, and \(g_t\) is a channel-wise
log-decay.  Inference memory is constant in sequence length.  The layer input
is the concatenation of the glimpse latent and the current move embedding, so
erase and write can, in principle, treat path coordinates differently from
scene content.  That is a memory-edit hypothesis, not a claim that
Equation~\ref{eq:gdn2} yields class-aligned features.

\section{Predictor morph recipe}
\label{app:predictor-grow}

Each predictor growth step is a function-preserving expansion: it copies the
observer and the existing residual blocks, appends identity-initialized
residuals, and zero-pads the SelfHyper rank, and source and destination
outputs must match on identical inputs before any optimizer step. Residual MLP width,
SelfHyper refinement depth, and the other conditioning settings stay fixed.
Only \(\phi_{4,256}\) trains from scratch (100 epochs: 20-epoch warmup to peak
learning rate \(3{\times}10^{-4}\), then a \(300\)-epoch cosine schedule
stopped at epoch \(100\)).  After the expansion and the output check, each growth step trains only the new
parameters for \(1\) epoch, adapts the whole predictor for \(5\) epochs with the
observer frozen, and then trains observer and predictor jointly for \(30\)
epochs on a schedule of its own.  This gives \(100+3\times 36=208\) epochs per
observer in total.
Global batch stays \(1024\) over eight GPUs.
For CCPL-S and CCPL-B, microbatch/accumulation is \(128/1\) for \(\phi_{4,256}\),
then \(64/2\), \(32/4\), and \(16/8\).  For CCPL-L it is
\(32/4\), \(32/4\), \(16/8\), and \(16/8\), respectively.

Denoiser parameter counts (millions) depend on observer
width because the denoiser conditions on \(h_t\):

\begin{center}
\small
\begin{tabular}{lcccc}
    \toprule
    & & & \multicolumn{2}{c}{Denoiser params} \\
    \cmidrule(lr){4-5}
    Predictor & MLP depth \(d\) & SelfHyper rank \(r\) &
    CCPL-S & CCPL-B \\
    \midrule
    \(\phi_{4,256}\) & 4 & 256 & \(45.0\)M & \(49.5\)M \\
    \(\phi_{8,512}\) & 8 & 512 & \(117.8\)M & \(134.6\)M \\
    \(\phi_{12,1024}\) & 12 & 1024 & \(275.5\)M & \(324.3\)M \\
    \(\phi_{16,1280}\) & 16 & 1280 & \(442.7\)M & \(523.5\)M \\
    \bottomrule
\end{tabular}
\end{center}

\subsection{Pretraining loss histories}
\label{app:pretraining-losses}

\begin{figure*}[t]
    \centering
    \includegraphics[width=0.75\linewidth]{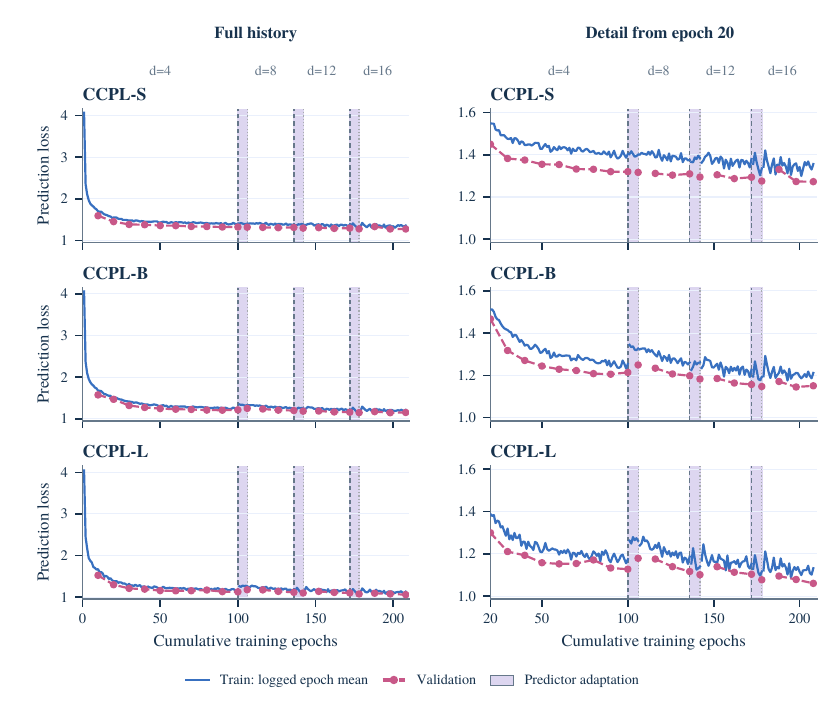}
    \caption{\textbf{Pretraining prediction loss.} Rows show the three observer
    configurations. Left: complete \(208\)-epoch schedules; right: detail from
    epoch \(20\). Training curves average logged loss samples within each
    epoch, rather than all training batches; validation markers show recorded
    epoch losses. Dashed vertical lines mark predictor growth at epochs
    \(100,136,172\); shaded bands mark the six-epoch adaptation phases, and
    dotted boundaries start the joint-training schedules. \(d\) denotes
    predictor depth. Lines are not joined across runs. These are pretraining
    flow-matching losses, distinct from terminal spatial-query MSE.}
    \label{fig:pretraining-losses}
\end{figure*}

Figure~\ref{fig:pretraining-losses} documents optimization across the complete
progressive pretraining schedules for all three observers.  Each curve uses
the recorded loss history, including the predictor-only adaptation phases;
no additional smoothing is applied.  Growth changes predictor capacity and
restarts the optimization schedule. %so these trajectories do not isolate a capacity or training-duration effect on recognition.

\FloatBarrier

\section{Transfer to Oxford 102 Flowers}
\label{app:flowers}

This section asks whether the acquisition effect measured on ImageNet carries
over to a dataset none of the components were trained on. The codec,
observer, predictor and explorer stay frozen at the ImageNet checkpoints
selected in Section~\ref{sec:protocol} (cycle \(900\) for CCPL-B, \(1200\)
for CCPL-L); only linear heads are fit on the new dataset.

\paragraph{Data and splits.}
We use all \(8{,}189\) images of Oxford 102 Flowers~\citep{nilsback2008automated}.
The main result uses the standard split: heads fit on the union of the
official training and validation sets (\(2{,}040\) images: \(10\) training
and \(10\) validation images per class)
and are scored on the official test set (\(6{,}149\) images). We also report
a second, roughly 8:1:1 re-split that fits \(7{,}370\) images and tests \(819\)
(Table~\ref{tab:flowers-kaggle}). Its training images include \(4{,}911\) of
the standard test images, so its accuracies are not comparable to published
Flowers-102 results, and its small test set gives wide intervals.

\paragraph{Protocol.}
Extraction follows the ImageNet recognition protocol: one deterministic
\(256{\times}256\) center crop per image, \(1024\) glimpses from the center at
\(s{=}1\), bfloat16 with blocks of \(4\) (CCPL-B) or \(64\) (CCPL-L), and
the same action and query seeds. We compare the learned explorer, the matched
random walk, and the two lattice scans with the highest ImageNet final-feature
accuracy, Golden and Spiral. Heads use the ImageNet recipe unchanged
(Section~\ref{sec:readout}). No hyperparameter is selected, so validation
images join the fit set. With at most \(7{,}370\) fit images and batch
\(8192\), each epoch is a single full-batch step. Differences from the matched
random walk are
paired on the same test images, with \(95\%\) image-bootstrap intervals from
\(10{,}000\) resamples. %They do not cover pretraining or explorer seeds.

\paragraph{Results.}
On the standard split, the direction of the ImageNet acquisition effect
transfers (Table~\ref{tab:flowers}). Learned scanning raises final-feature
top-1 over the matched random walk by \(3.24\) points on CCPL-L
(\([1.85, 4.55]\)). On CCPL-B the gain is \(1.30\) points, and its interval
\([-0.15, 2.72]\) includes zero. As on ImageNet, the mean-feature readout moves
the other way: learned scanning is \(6.07\) and \(2.75\) points below the
matched random walk. The second split shows the same signs, with larger
final-feature gains of
\(5.01\) and \(7.94\) points (both intervals exclude zero).

Lattice scans dominate much more strongly here than on ImageNet. On the standard
split, Golden scanning exceeds the matched random walk by \(26.00\) and
\(25.13\) final-feature
points and by \(3.87\) and \(5.85\) mean-feature points. It exceeds the learned
explorer on both readouts and both CCPL models. Spiral scanning also gains
\(20.85\) and \(15.19\) final-feature points over the matched random walk, but
falls below it on the mean feature. The small fit set may amplify the
final-feature overfitting of the lattice-scan linear recipe observed on
ImageNet, and the explorer was trained
only on ImageNet. These results therefore support transfer of the
learned-versus-random-walk ordering on the final feature.
%, not of learned acquisition as the strongest scan.

\begin{table}[htbp]
    \centering
    \caption{Oxford 102 Flowers linear-probe top-1 (\%) on the standard split (fit \(2{,}040\), test \(6{,}149\)) at \(T{=}1024\) glimpses. All
    components are frozen at their ImageNet checkpoints.}
    \label{tab:flowers}
    \small
    \begin{tabular}{lrrrr}
        \toprule
        & \multicolumn{2}{c}{CCPL-B} & \multicolumn{2}{c}{CCPL-L} \\
        \cmidrule(lr){2-3}\cmidrule(lr){4-5}
        Scan & Final & Mean & Final & Mean \\
        \midrule
        Random walk & 31.05 & 63.90 & 25.66 & 62.27 \\
        Learned & 32.35 & 57.83 & 28.90 & 59.52 \\
        \midrule
        Golden & 57.05 & 67.77 & 50.79 & 68.12 \\
        Spiral & 51.89 & 59.59 & 40.85 & 59.99 \\
        \bottomrule
    \end{tabular}
\end{table}

\begin{table}[htbp]
    \centering
    \caption{Oxford 102 Flowers top-1 (\%) on the 8:1:1 re-split (fit
    \(7{,}370\), test \(819\)). Its fit set contains \(4{,}911\) standard test
    images, so it is not comparable to published results.}
    \label{tab:flowers-kaggle}
    \small
    \begin{tabular}{lrrrr}
        \toprule
        & \multicolumn{2}{c}{CCPL-B} & \multicolumn{2}{c}{CCPL-L} \\
        \cmidrule(lr){2-3}\cmidrule(lr){4-5}
        Scan & Final & Mean & Final & Mean \\
        \midrule
        Random walk & 47.37 & 74.36 & 41.39 & 77.17 \\
        Learned & 52.38 & 72.89 & 49.33 & 75.09 \\
        \midrule
        Golden & 67.52 & 79.00 & 66.91 & 80.71 \\
        Spiral & 65.69 & 72.41 & 61.78 & 77.17 \\
        \bottomrule
    \end{tabular}
\end{table}

\section{Additional experimental results}
\label{app:additional-results}

\subsection{Lattice scanning patterns}
\label{app:fixed-scans}

Table~\ref{tab:acquisition} reports all nine lattice patterns alongside the
learned scan and matched random-walk references. A lattice path observes the center first,
then the first \(1023\) positions in a \(32{\times}32\) lattice with
\(8\)-pixel stride, keeping each image's initial scale after the scale bounds are applied.
The ordering determines which final lattice cell is omitted; these paths do
not have exactly identical coverage. The Shuffled grid samples a lattice order
per image under a recorded seed. Raster and snake variants traverse the same
lattice in different orders. Golden~\citep{choi2026mambaeye} uses a
golden-ratio stride through the flattened lattice, adjusted to be coprime to
its size so that it visits every lattice cell before repeating. All lattice
patterns hold scale constant.

All heads use the full-data protocol in Appendix~\ref{app:reproducibility}.
The CCPL-B lattice scans use float32 with observation blocks of \(64\), so their
same-regime random-walk reference reaches \(16.54\%\) final-feature and \(26.72\%\)
mean-feature top-1 in that regime, with latent MSE \(0.873\) and pixel
MSE \(0.0352\). Its similar recognition scores to
the bfloat16/block-\(4\) matched random walk do not establish numerical invariance
of the closed-loop learned policy.  All CCPL-L scans use bfloat16/block-\(64\).
%No new explorer checkpoint is selected for this comparison.

\subsection{Two-layer readout on frozen features}
\label{app:mlp-readout}

This section asks whether the CCPL-L acquisition pattern in
Table~\ref{tab:acquisition} is specific to a linear head. The codec, observer,
predictor, and explorer stay frozen at the cycle-\(1200\) checkpoint. Heads
read the same cached final and mean features as the linear probes, from one
\(1024\)-glimpse pass on each of the \(50{,}000\) validation images. The
CCPL-B observer is not included.

The two-layer head is a linear layer, a GELU, dropout, and a linear layer,
with hidden width \(2048\). It is trained for \(100\) epochs at batch size
\(8192\), learning rate \(3\times10^{-4}\), dropout \(0.7\), and weight decay
\(0.2\). A separate linear head reads the concatenation of the final and mean
features, with learning rate \(3\times10^{-3}\) and weight decay \(0.5\).
Both settings were selected by top-1 accuracy on \(51{,}247\) held-out training
images from the random-walk arm (every training image whose index is divisible
by \(25\)), then used unchanged for every scan. Official validation images were
not used for that choice. %The linear-probe recipe in Appendix~\ref{app:reproducibility} is different, so the gap between a linear head and this two-layer head is not an isolated test of linearity.

Table~\ref{tab:acquisition} reports the two-layer and Concat heads for every
scan. Against the matched random walk, the learned scan's two-layer
final-feature advantage is \(1.56\) points (paired \(95\%\) image-bootstrap
interval \([+1.21,+1.92]\)), its two-layer mean-feature change is \(-0.52\)
points (\([-0.83,-0.20]\)), and its Concat change is \(-0.14\) points
(\([-0.48,+0.21]\)). %These intervals cover evaluation images, not training seeds.

The Concat head does not raise accuracy the way the two-layer head does, and it
ranks the learned scan last. Under the two-layer head, the learned scan's
mean-feature deficit narrows (it ranks \(6\)th of \(11\) scans rather than
\(10\)th), but the lattice scans' final-feature lead remains. CCPL features are
trained for next-glimpse prediction, and nothing in the objective
(Equation~\ref{eq:flow-loss}) asks them to be linearly separable by class; as
reported for masked autoencoders~\citep{he2022mae}, class information is present
but less linearly separable, so linear probes may understate it.

\subsection{The explorer on other base scans}
\label{app:explorer-base-scans}

The explorer is trained to steer the pretraining random walk, but the same
checkpoint can steer any base scan: it chooses every eighth move, and the base
scan supplies the moves in between. Table~\ref{tab:explorer-base-scans} applies
the final explorer (cycle \(1800\)) without retraining to the random walk, the
Shuffled grid and Spiral, with the frozen CCPL-L model in FP32 on all
\(50{,}000\) validation images; linear heads follow the common recipe. A Spiral
explorer trained from scratch on the Spiral base scan reaches \(0.892\) latent
MSE, slightly below the walk-trained explorer's \(0.904\).

\begin{table*}[t]
    \centering
    \caption{\textbf{The final explorer steering different base scans.} CCPL-L,
    FP32, explorer cycle \(1800\), \(1024\) glimpses, \(50{,}000\) validation
    images. Spatial-query MSE: base scan \(\rightarrow\) with explorer, and the relative
    change. Top-1: explorer minus base scan, linear heads, in points. Brackets:
    paired \(95\%\) image-bootstrap intervals (\(10{,}000\) resamples).}
    \label{tab:explorer-base-scans}
    \footnotesize
    \setlength{\tabcolsep}{4pt}
    \begin{tabular}{lcccc}
        \toprule
        Base scan & Latent MSE & Pixel MSE & Final top-1 & Mean top-1 \\
        \midrule
        Random walk & \(0.805\rightarrow0.762\), \(-5.32\%\) {\scriptsize[\(-5.48,-5.16\)]} & \(0.0273\rightarrow0.0210\), \(-23.1\%\) & \(+1.07\) {\scriptsize[\(+0.72,+1.43\)]} & \(-0.85\) {\scriptsize[\(-1.23,-0.48\)]} \\
        Shuffled grid & \(0.927\rightarrow0.912\), \(-1.57\%\) {\scriptsize[\(-1.63,-1.51\)]} & \(0.0416\rightarrow0.0404\), \(-3.0\%\) & \(-0.57\) {\scriptsize[\(-0.93,-0.21\)]} & \(-0.57\) {\scriptsize[\(-0.88,-0.26\)]} \\
        Spiral & \(0.964\rightarrow0.904\), \(-6.16\%\) {\scriptsize[\(-6.22,-6.11\)]} & \(0.0483\rightarrow0.0387\), \(-19.9\%\) & \(-0.49\) {\scriptsize[\(-0.85,-0.12\)]} & \(+0.99\) {\scriptsize[\(+0.64,+1.34\)]} \\
        \bottomrule
    \end{tabular}
\end{table*}

The explorer lowers spatial-query error on every base scan, but its recognition effect
changes sign with the base scan: it raises the final-feature accuracy only on
the random walk and lowers it on both lattice scans.

\subsection{Averaging features over several walks}
\label{app:multiwalk}

This section gives the protocol and paired uncertainty for
Table~\ref{tab:multiwalk}. The codec, CCPL-L observer, predictor and explorer
stay frozen; the explorer is the final checkpoint (cycle \(1800\)), so no
category label enters its selection. Walk \(j\in\{1,\dots,8\}\) of an image uses
action seed \(2000020+(j-1)\cdot1000003\); the explorer's runs sample its
stochastic policy with the same seeds. Every walk has \(1024\) glimpses on the
\(256\times256\) image. For each \(k\in\{1,2,4,8\}\), the final and mean features
of walks \(1,\dots,k\) are averaged per image on all \(1{,}281{,}167\) training and
all \(50{,}000\) validation images, and a fresh head is fit on the averaged
training features. Features of walks \(1\)--\(3\) (random walk) and \(1\)--\(2\)
(explorer) were extracted in FP32 and the rest in TF32; TF32 changes a
random-walk feature by about \(10^{-3}\) and leaves its accuracy unchanged, while
for the explorer it changes the sampled trajectories, so those runs are further
samples of its policy. Each single walk \(j\ge2\), probed on its own, scores
within \(0.3\) points of walk \(1\) for both scans.

Linear heads follow the common recipe of Section~\ref{sec:protocol}. The
two-layer head is a linear layer to \(4096\) units, a GELU, dropout and a linear
layer to the \(1000\) classes, trained at batch size \(8192\); unlike
Appendix~\ref{app:mlp-readout}, its setting was chosen for this study: learning rate \(10^{-3}\), \(30\)
epochs, dropout \(0.5\) and weight decay \(0.5\), selected by mean top-1 over
both scans and both readouts on \(50{,}000\) held-out training images of walk
\(1\) and then used unchanged for every \(k\). Table~\ref{tab:multiwalk-paired}
reports random walk minus explorer with paired \(95\%\) image-bootstrap
intervals (\(10{,}000\) resamples). The intervals cover evaluation images only,
not head-fitting seeds.

With two walks the random walk is already ahead, and with eight its lead under
the two-layer head is \(3.10\) points on the final feature and \(2.58\) on the
mean feature. Averaging helps both scans: eight walks raise the random walk's
final-feature top-1 from \(18.35\%\) to \(25.56\%\) with a linear head and from
\(26.18\%\) to \(37.67\%\) with a two-layer head (Table~\ref{tab:multiwalk}).

\begin{table*}[t]
    \centering
    \caption{\textbf{Random walk minus explorer, top-1 points, with features averaged over \(k\) walks.}
    Paired \(95\%\) image-bootstrap intervals over the \(50{,}000\) validation
    images. Positive values favor the random walk.}
    \label{tab:multiwalk-paired}
    \footnotesize
    \begin{tabular}{rcccc}
        \toprule
        & \multicolumn{2}{c}{Linear} & \multicolumn{2}{c}{Two-layer} \\
        \cmidrule(lr){2-3}\cmidrule(lr){4-5}
        \(k\) & Final & Mean & Final & Mean \\
        \midrule
        1 & \(-1.07\) \([-1.43,-0.72]\) & \(+0.85\) \([+0.48,+1.23]\) & \(-1.12\) \([-1.50,-0.74]\) & \(+1.38\) \([+1.04,+1.73]\) \\
        2 & \(+0.37\) \([+0.01,+0.73]\) & \(+1.09\) \([+0.72,+1.45]\) & \(+0.77\) \([+0.40,+1.16]\) & \(+1.96\) \([+1.63,+2.29]\) \\
        4 & \(+1.74\) \([+1.39,+2.11]\) & \(+1.36\) \([+1.00,+1.71]\) & \(+2.33\) \([+1.96,+2.71]\) & \(+2.61\) \([+2.30,+2.93]\) \\
        8 & \(+2.26\) \([+1.89,+2.64]\) & \(+1.60\) \([+1.25,+1.94]\) & \(+3.10\) \([+2.75,+3.46]\) & \(+2.58\) \([+2.26,+2.89]\) \\
        \bottomrule
    \end{tabular}
\end{table*}

\subsection{Does the explorer use image content?}
\label{app:explorer-content}

The explorer reads the frozen history feature, so its decisions may depend on
the image, or it may have learned one movement pattern that it applies to every
image. We separate the two on \(4{,}096\) ImageNet validation images drawn
uniformly at random (seed \(17\)), a sample of the full validation set, with the
frozen CCPL-L observer in FP32. Table~\ref{tab:explorer-content} reports the
final explorer (cycle \(1800\)) and the cycle-\(1200\) checkpoint.

\paragraph{Identical history.}
Every image receives the same random-walk noise and the same policy noise, and
the policy acts deterministically (its mean action). Until the first decision,
which sets the move to glimpse \(8\), all poses and moves are then the same, so
any difference between images in that decision can come only from what the
observer has seen. This holds exactly for \(3{,}880\) of the \(4{,}096\) images; the
others already differ before the first decision and are excluded. Feeding one
image to every row gives zero spread, so the spread is not numerical noise. We
compare the spread of the first decision across images, in the pre-squashing
action space, with the policy's own sampling standard deviation in that space.

\paragraph{What the decision follows.}
Image detail is the gradient magnitude of the gray-level image. We correlate the
first change in log-scale with the mean detail in the central \(48{\times}48\)
pixels, and the first vertical and horizontal pan with the difference in detail
between the lower and upper, and right and left, halves within \(64\) pixels of
the center. Class dependence is the share of first-decision variance explained
by the class (\(\eta^2\)), compared with \(200\) random permutations of the labels.

\paragraph{Where it lands.}
In ordinary stochastic rollouts with per-image noise, we measure the mean detail
in a \(16{\times}16\) window at each of the \(128\) poses the explorer chooses, and
at the pose the random walk reaches at the same step with the same noise.
Intervals are \(2{,}000\)-resample image bootstraps.

\begin{table*}[t]
    \centering
    \caption{\textbf{Content dependence of explorer decisions} on a sample of
    \(4{,}096\) ImageNet validation images, CCPL-L. Spread ratios divide the
    standard deviation of the first decision across images by the policy's
    sampling standard deviation; later decisions are the 2nd to 128th. Detail is
    image gradient magnitude (\(\times10^{3}\)). Brackets: \(95\%\) image-bootstrap
    intervals.}
    \label{tab:explorer-content}
    \footnotesize
    \setlength{\tabcolsep}{3pt}
    \begin{tabular}{lcc}
        \toprule
        & Cycle \(1800\) & Cycle \(1200\) \\
        \midrule
        \multicolumn{3}{l}{\emph{Spread across images / policy sampling std}} \\
        \quad First decision, vertical pan & \(0.045\) & \(0.035\) \\
        \quad First decision, horizontal pan & \(0.031\) & \(0.028\) \\
        \quad First decision, log-scale & \(0.094\) & \(0.080\) \\
        \quad Later decisions, largest & \(0.147\) & \(0.116\) \\
        \quad One image repeated & \(0\) & \(0\) \\
        \midrule
        \multicolumn{3}{l}{\emph{Correlation of the first decision with}} \\
        \quad Log-scale vs.\ center detail & \(-0.23\) {\scriptsize[\(-0.26,-0.20\)]} & \(-0.35\) {\scriptsize[\(-0.38,-0.32\)]} \\
        \quad Vertical pan vs.\ lower\(-\)upper detail & \(+0.07\) {\scriptsize[\(+0.04,+0.10\)]} & \(-0.03\) {\scriptsize[\(-0.06,+0.01\)]} \\
        \quad Horizontal pan vs.\ right\(-\)left detail & \(+0.05\) {\scriptsize[\(+0.02,+0.08\)]} & \(+0.02\) {\scriptsize[\(-0.01,+0.05\)]} \\
        \quad Class, \(\eta^2\) (permuted) & \(0.296\) (\(0.253\)) & \(0.298\) (\(0.253\)) \\
        \midrule
        \multicolumn{3}{l}{\emph{Detail at chosen poses (image mean \(50.3\))}} \\
        \quad Explorer \(-\) walk, same step & \(0.00\) {\scriptsize[\(-0.14,+0.14\)]} & \(+0.02\) {\scriptsize[\(-0.12,+0.15\)]} \\
        \bottomrule
    \end{tabular}
\end{table*}

The explorer does use the image, but only weakly. Its first decision varies
across images by less than a tenth of its own sampling noise, and later
decisions by less than a sixth. The clearest dependence is on scale: the more
detail at the center, the lower the first change in log-scale (\(r=-0.23\) for
the final explorer). Pan follows the side with more detail only slightly
(\(r\le0.07\)), and the class explains slightly more of the first decision than
shuffled labels do (\(p=0.005\), the smallest value \(200\) permutations allow).
Yet the poses the explorer chooses contain no more detail than the walk's own
moves at the same steps. Its lower spatial-query error therefore comes mainly from a
movement strategy that it applies to every image, not from steering towards
informative regions of each image, and we make no claim of image-adaptive
acquisition.

\subsection{Explorer checkpoint selection and training cost}
\label{app:explorer-development}

Every \(300\) explorer updates, development heads fit \(50{,}000\) training
images and score \(5{,}000\) held-out training images. These use a lightweight
recipe separate from the full-data evaluation in Table~\ref{tab:acquisition}.
The highest development final-feature top-1 selected cycle \(900\) for
CCPL-B and cycle \(1200\) for CCPL-L; both selections were fixed before
official validation was scored. Category labels therefore enter checkpoint
selection, although they are absent from the explorer reward.

Both explorer runs completed \(1800\) updates and \(230{,}400\) trajectories.
On four training GPUs per run, CCPL-B required \(9.11\) wall-clock hours
(\(36.46\) GPU-hours), and CCPL-L required \(10.19\) hours
(\(40.76\) GPU-hours).  These totals exclude the independent evaluators,
full-data extraction, linear-head fitting and spatial-query decoding; they
are not end-to-end training cost or deployment latency.

\subsection{Matched spatial-query error and paired uncertainty}
\label{app:reconstruction-status}

Spatial-query error uses the same \(50{,}000\) validation images as recognition,
with cached raw terminal features and each scan's actual final pose.
Absolute queries at scales \(\{0.5,1,2,4\}\), \(16\) per scale, and generation
noise are paired by image; the report verifies matching checksums across arms.
Two predictions use \(8\) Euler steps each. Latent samples are averaged before
squared error; for pixel MSE each sample is decoded and clipped to \([0,1]\)
before averaging. These are queried-patch errors, not dense image MSE.

Table~\ref{tab:paired-effects} gives paired \(95\%\) image-bootstrap intervals
(\(10{,}000\) resamples, seed \(17\)) for recognition. Learned scans improve
final-feature recognition on both CCPL models relative to their matched random
walks, and also lower terminal latent and pixel spatial-query MSE on both
(Table~\ref{tab:acquisition}); all four paired intervals of the MSE
difference exclude zero. The
CCPL-B mean-feature loss excludes zero; the CCPL-L mean-feature interval
includes zero. These intervals do not measure training-seed variability.
Spatial-query comparisons use the newly evaluated random-walk arm, not the
training reward's calibration denominator.

\begin{table}[htbp]
\centering
\caption{Learned versus matched random-walk acquisition on \(50{,}000\)
validation images. Effects are learned minus random walk in top-1 percentage
points; positive favors learned. Intervals are paired image bootstraps.}
\label{tab:paired-effects}
\small
\begin{tabular}{llrr}
\toprule
Observer & Outcome & Effect & \(95\%\) interval \\
\midrule
CCPL-B & Final top-1 (pp) & \( +1.18 \) & \([+0.84,+1.52]\) \\
 & Mean top-1 (pp) & \( -2.70 \) & \([-3.05,-2.36]\) \\
\midrule
CCPL-L & Final top-1 (pp) & \( +1.34 \) & \([+0.98,+1.71]\) \\
 & Mean top-1 (pp) & \( -0.36 \) & \([-0.71,+0.01]\) \\
\bottomrule
\end{tabular}
\end{table}

The spatial-query effect depends on query scale (Table~\ref{tab:recon-scales}).
On CCPL-B, learned scanning has higher finest-scale latent error than the
random walk (\(0.616\) against \(0.604\)), despite lower overall error.
Its pixel error is lower at every reported scale on both observers. The scale-specific results
concern this terminal-query protocol, not a controlled test of unseen-scale
generalization.

\begin{table*}[t]
\centering
\caption{Per-scale terminal spatial-query MSE on \(50{,}000\) validation images,
with latent MSE to three decimals and pixel MSE to four. On CCPL-B, the
random walk and learned scan use bfloat16/block-4, and Golden and its
random-walk reference use float32/block-64; all CCPL-L scans use
bfloat16/block-64. Each scan's paired interval against its random-walk
reference excludes zero at every scale.}
\label{tab:recon-scales}
\begin{tabular}{lllrrrr}
\toprule
Observer & Scan & Space & \(s=0.5\) & \(s=1\) & \(s=2\) & \(s=4\) \\
\midrule
CCPL-B & Random walk & Latent & 0.604 & 0.812 & 0.974 & 1.098 \\
 & Random walk & Pixel & 0.0385 & 0.0363 & 0.0339 & 0.0324 \\
 & Learned & Latent & 0.616 & 0.804 & 0.941 & 1.020 \\
 & Learned & Pixel & 0.0346 & 0.0312 & 0.0277 & 0.0241 \\
 & Random walk (float32) & Latent & 0.604 & 0.813 & 0.976 & 1.099 \\
 & Random walk (float32) & Pixel & 0.0385 & 0.0362 & 0.0339 & 0.0323 \\
 & Golden (float32) & Latent & 0.661 & 0.891 & 1.103 & 1.322 \\
 & Golden (float32) & Pixel & 0.0571 & 0.0571 & 0.0560 & 0.0555 \\
\midrule
CCPL-L & Random walk & Latent & 0.555 & 0.757 & 0.894 & 1.011 \\
 & Random walk & Pixel & 0.0289 & 0.0270 & 0.0254 & 0.0282 \\
 & Learned & Latent & 0.552 & 0.750 & 0.876 & 0.931 \\
 & Learned & Pixel & 0.0258 & 0.0239 & 0.0215 & 0.0200 \\
 & Golden & Latent & 0.665 & 0.902 & 1.124 & 1.380 \\
 & Golden & Pixel & 0.0613 & 0.0611 & 0.0602 & 0.0617 \\
\bottomrule
\end{tabular}
\end{table*}

Golden has higher spatial-query error than its same-regime random-walk reference
at every reported query scale (Table~\ref{tab:recon-scales}), despite its
strong final-feature recognition. Its aggregate latent and pixel MSE are
\(0.994\) and \(0.0564\) against \(0.873\) and \(0.0352\) for its random-walk
reference on CCPL-B, and \(1.018\) and \(0.0611\) against \(0.804\) and
\(0.0274\) on CCPL-L; all paired intervals, aggregate and per scale,
exclude zero. The small
observer's Golden/random-walk pair uses float32/block-64, distinct from the
learned/random-walk
bfloat16/block-4 pair. These results reinforce that spatial-query error and
linear-probe accuracy rank scanning patterns differently.
Adversarial examples expose the same gap: an image that differs from a
correctly classified one by an imperceptibly small perturbation, and so is almost
identical to it in pixel error, can be assigned a different category by the
classifier~\citep{szegedy2014intriguing,goodfellow2015explaining}. Small
spatial-query error therefore does not guarantee that a representation keeps the
evidence a category readout relies on. These errors concern queried patches;
neither lower MSE nor higher linear-probe accuracy establishes total information
sufficiency.

\subsection{Efficiency measurements}
\label{app:efficiency}

Table~\ref{tab:efficiency} separates observation cost from optional query
generation. Both stages are measured on one NVIDIA H100 80GB (PyTorch 2.11,
CUDA 12.8, flash-linear-attention 0.5.2) in bf16 at batch size 16, with the same
acquisition block size (64) for every row. Each measurement runs five warmup
batches and then 50 timed batches bracketed by device synchronization; we report
the median time per image. Observation time starts from preprocessed images on
the device and includes crop extraction, the codec, observer, policy when used,
and the classification head; query time starts from the cached terminal feature
and includes the predictor and decoder. Peak accelerator memory is measured
separately for the two stages, each in its own process with only that stage's
weights resident. Queries are fixed at 64 per image (16 at each of the scales
0.5, 1, 2 and 4), with two generation samples and eight Euler steps. The learned
scan is slower than the matched random walk because the policy decides every eight
glimpses, so only the prescribed moves between decisions are processed as a
block. Neither constant-size recurrent memory nor a matched observation budget
alone establishes a measured speed or memory advantage.

\begin{table*}[t]
    \centering
    \caption{\textbf{Inference cost.} One H100, bf16, batch size 16, block
    size 64. All rows use \(1024\) glimpses. Observation and query columns
    report median milliseconds per image and peak accelerator memory in GiB,
    including resident weights. 
    }
    \label{tab:efficiency}
    \small
    \begin{tabular}{llrrrr}
        \toprule
        & & \multicolumn{2}{c}{Observation} & \multicolumn{2}{c}{Queries} \\
        \cmidrule(lr){3-4}\cmidrule(lr){5-6}
        Backbone & Input / scan & ms/image & GiB & ms/image & GiB \\
        \midrule
        CCPL-B & Random walk & 26.6 & 0.30 & 152.2 & 2.05 \\
        CCPL-B & Learned & 248.0 & 0.28 & 145.6 & 2.05 \\
        CCPL-L & Random walk & 40.3 & 1.23 & 146.4 & 2.67 \\
        CCPL-L & Learned & 455.0 & 1.21 & 143.9 & 2.67 \\
        \bottomrule
    \end{tabular}
\end{table*}

\subsection{Beyond the training length and image size: details}
\label{app:variable-size}

All rows of Table~\ref{tab:variable-size} use pretraining-law random walks from
the image center (block (d) starts at scale \(8\); see Image size below), the same query scales and decoding as
Section~\ref{sec:query}, and FP32 inference.

\paragraph{Length.} Doubling the history to \(2048\) glimpses lowers latent and
pixel error slightly. The latent rise at \(4096\) glimpses is driven by fine
query scales. In the retention test, the full history is better than a
history feature of only the last \(1024\) glimpses at every query scale; this measures recall of observed
content beyond the training length, not completion of unseen content.

\paragraph{Image size.} At \(2048{\times}2048\) pixels the \(1024\) glimpses
cover only \(5.4\%\) of the image instead of \(16.1\%\) at \(1024{\times}1024\). Most ImageNet crops are
smaller than these sizes and are upsampled, so this sweep tests image size and
coverage, not added detail. The detail test therefore uses DIV2K and Flickr2K
photos: each center crop is downsampled to \(256\), \(512\) or \(1024\) pixels or
kept native, and every version is then resized to \(2048{\times}2048\), so the
versions differ only in how much real detail they contain. All versions share
one walk and native targets. The detail test starts the walk at scale \(8\) and scales the queries by \(8\), so its layout matches a \(256\)-pixel image. Error stays within \(0.025\) latent and
\(0.0004\) pixel across source resolutions.

\paragraph{Recognition.} Linear heads are fit on all \(1{,}281{,}167\) ImageNet
training images and scored on all \(50{,}000\) validation images, using the
final feature of pretraining-law walks from the image center in FP32;
accuracies average three head seeds, and intervals are paired \(95\%\)
image-bootstrap intervals for one seed. Heads whose learning rate is chosen on
held-out training images raise each accuracy by \(0.26\) to \(0.37\) points and
change neither difference by more than \(0.11\) points.

\subsection{Spatial-query protocol and conditioning diagnostics}
\label{app:query-diagnostics}

Table~\ref{tab:query} uses the same frozen CCPL-L model as the
acquisition comparison, with the pretraining random walk alone. An
explorer checkpoint supplies configuration only; no learned action is used.
Each validation image is resized to short side \(293\), center-cropped to
\(256\), and observed at history lengths \(64,128,256,512,1024\) along one recorded
trajectory. Evaluation uses bfloat16, observation blocks of \(64\), and
batches of \(32\) per process across eight processes. The action seed is
\(2000020\), and the fresh query/noise seed is \(7000020\). 
%These query draws differ from the acquisition comparison, so its random-walk reference MSE is not replaced by the Table~\ref{tab:query} value.

Each image has \(16\) jittered-grid queries at each of four scales
\(\{0.5,1,2,4\}\), held fixed across prefixes and controls. Each query
averages two samples generated from Gaussian noise with eight Euler steps.
Latents are averaged before latent MSE; decoded samples are individually
clamped to \([0,1]\), averaged, then compared with the raw queried pixels.
All-query errors average dimensions, queries and images. Unobserved-query
errors instead pool eligible queries across images. Image-bootstrap intervals
use \(10{,}000\) resamples with seed \(17\), taking the \(2.5\)th and
\(97.5\)th percentiles; paired controls resample the same images, and
unobserved-query intervals resample image-level error sums and eligible
counts together. 
%They do not quantify variation over training seeds.

The final-glimpse control initializes fresh recurrent memories, processes the
recorded final glimpse and its executed move, and queries from the recorded
final pose. Both query-move shuffle controls keep the final feature, targets and
noise fixed while applying a per-image derangement to query-move conditioning.
One shuffles all \(64\) queries; the other shuffles within each \(16\)-query
scale group. Table~\ref{tab:query-controls} reports the paired increases in
error. The within-scale control changes spatial conditioning without swapping
scales; all six reported intervals exclude zero.

\begin{table*}[t]
    \centering
    \caption{Conditioning perturbations minus the full \(1024\)-glimpse
    history: paired mean MSE differences and \(95\%\) image-bootstrap
    intervals on \(50{,}000\) validation images. %Positive differences indicate worse reconstruction after perturbation.
    }
    \label{tab:query-controls}
    \small
    \begin{tabular}{lrrrr}
        \toprule
        & \multicolumn{2}{c}{Latent MSE difference}
        & \multicolumn{2}{c}{Pixel MSE difference} \\
        \cmidrule(lr){2-3}\cmidrule(lr){4-5}
        Control & Mean & \(95\%\) CI & Mean & \(95\%\) CI \\
        \midrule
        Final-glimpse reset & 0.313 & [0.311, 0.314] & 0.0557 & [0.0553, 0.0560] \\
        Query-move shuffle (all) & 0.398 & [0.396, 0.400] & 0.0639 & [0.0635, 0.0643] \\
        Query-move shuffle (within scale) & 0.398 & [0.396, 0.400] & 0.0657 & [0.0653, 0.0662] \\
        \bottomrule
    \end{tabular}
\end{table*}

Eligibility is defined by source-pixel support boxes of side
\(16s\), folded through reflection. A query is unobserved only if its box
shares no source pixel with the union of observed glimpse boxes. The common
subset uses the full \(1024\)-glimpse mask for every prefix and control,
including the memory reset. It contains \(3748\) queries across \(2598\)
images, or \(0.12\%\) of all queries. At scales \(0.5,1,2,4\), the respective
query/image counts are \(2614/2158\), \(885/760\), \(202/165\) and
\(47/36\); image sets can overlap across scales. Consequently, the last
scale is only a sparse diagnostic of wholly unobserved support.

Mean image coverage rises from \(21.43\%\) at \(64\) glimpses to
\(98.33\%\) at \(1024\). If eligibility is recomputed at each history length,
counts shrink from \(1{,}544{,}144\) through \(874{,}350\), \(312{,}718\)
and \(55{,}054\) to \(3748\). Errors on those changing subsets are not a
matched comparison across history lengths; Table~\ref{tab:query} therefore uses
only the common subset.

\subsection{Random-initialization reference}
\label{app:random-init}

To measure what pretraining contributes, we repeat the recognition probe of
Appendix~\ref{app:variable-size} (image \(256\), \(T{=}1024\), FP32,
pretraining-law walk from the image center) with the CCPL-L observer
re-initialized at random (seed \(17\)); the frozen codec is unchanged. Both
observers see identical glimpse poses, so the comparison is paired per image.
Linear heads follow the common recipe, fit on all \(1{,}281{,}167\) training
images and scored on all \(50{,}000\) validation images. The random observer
reaches \(2.47\%\) final-feature and \(6.20\%\) mean-feature top-1, against
\(18.36\%\) and \(26.50\%\) for the pretrained observer: pretraining adds
\(15.90\) points on the final feature (paired \(95\%\) image-bootstrap interval
\([15.56, 16.23]\)) and \(20.30\) points on the mean feature (\([19.92, 20.67]\)).
Heads whose learning rate is chosen on held-out training images give the same
picture, with gains of \(16.26\) and \(22.11\) points. The intervals cover
evaluation images, not training seeds.

\section{Supplementary multiscale prediction}
\label{app:planned-figures}
\begin{figure*}[t]
    \centering
    \includegraphics[width=0.8\linewidth]{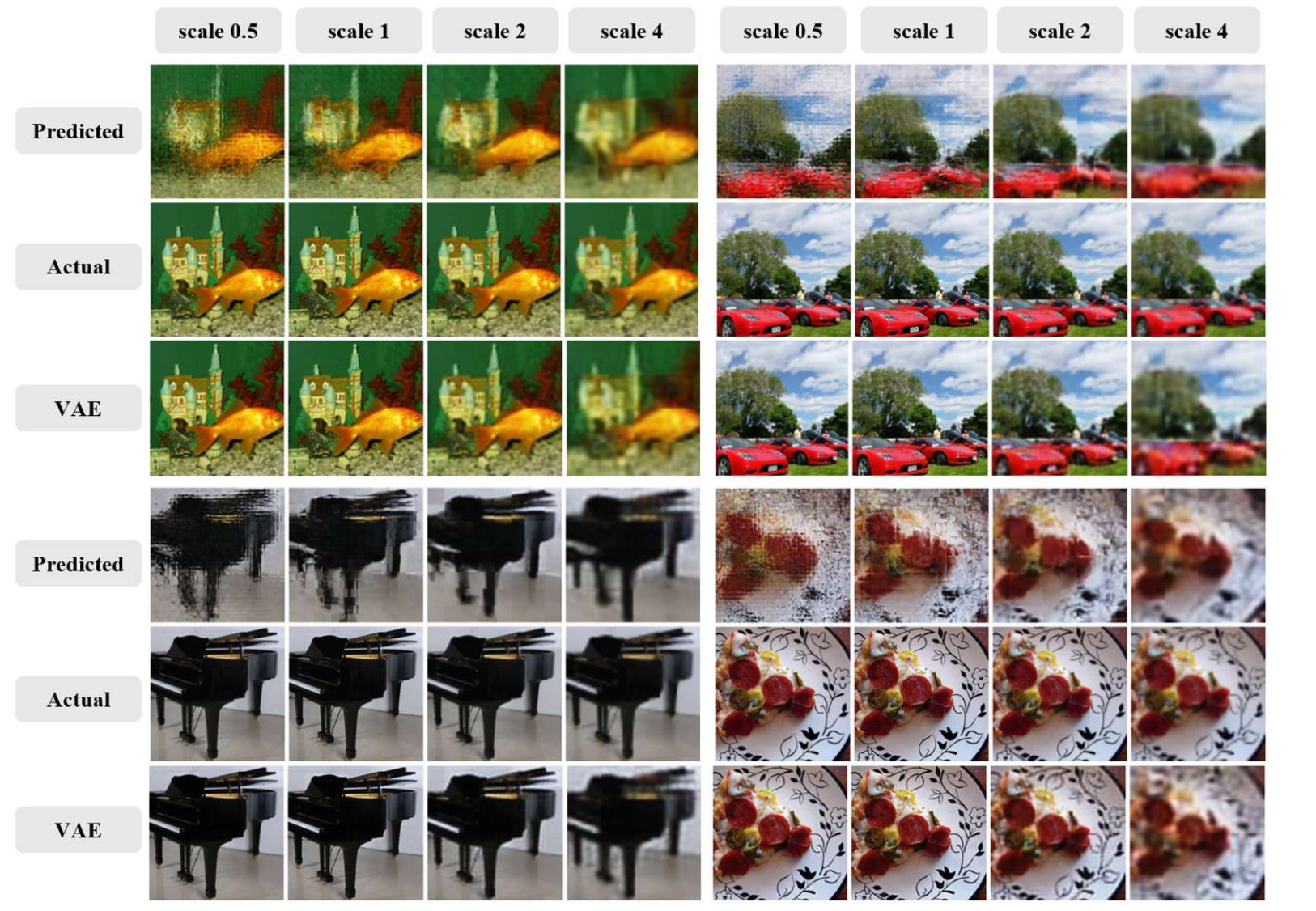}
    \caption{\textbf{Multiscale prediction from a single history feature.}
    Predicted mosaics from the final feature of the CCPL-L explorer after
    \(1024\) glimpses, and the ground-truth image (labeled ``actual'') at query
    scales \(0.5,1,2,4\). The same history feature conditions all predicted
    panels. The row labeled ``VAE'' is the frozen codec's reconstruction of the
    ground truth, so blur shared with that row comes from the codec rather than
    the prediction.}
    \label{fig:scene-belief}
\end{figure*}

Figure~\ref{fig:scene-belief} uses the final feature of the CCPL-L explorer
after \(1024\) glimpses;
the row labeled ``actual'' is the ground-truth image. The scan comparison
appears in the main text as Figure~\ref{fig:mosaics}. Neither
figure replaces the aggregate measurements in Tables~\ref{tab:query}
and~\ref{tab:acquisition}.

\section{Additional related-work context}
\label{app:additional-related}

\subsection{Predictive self-supervised learning}

Modern visual SSL organizes around a few supervision geometries.  Contrastive and distillation methods such as SimCLR, BYOL and DINO learn
invariance across augmented views of a fixed
image~\citep{chen2020simclr,grill2020byol,caron2021dino}.  Masked autoencoders
reconstruct missing pixels from a sparse visible context~\citep{he2022mae}.
Joint-embedding predictive architectures replace pixel reconstruction with
prediction in representation space: I-JEPA predicts masked target embeddings
from a context encoder~\citep{assran2023ijepa}, while V-JEPA extends feature
prediction to video~\citep{bardes2024vjepa}.  Non-contrastive regularizers such
as VICReg stabilize joint-embedding training without
negatives~\citep{bardes2022vicreg}.  LeJEPA combines a JEPA predictive loss
with Sketched Isotropic Gaussian Regularization~\citep{balestriero2025lejepa}.

\begin{table}[t]
    \centering
    \caption{
        \textbf{Comparison of CCPL and related predictive objectives.}
        % Where CCPL sits among self-supervised visual objectives, compared by supervision geometry rather than accuracy. ``Order'' is what fixes the sequence of observations seen during \emph{pretraining}.
    }
    \label{tab:ssl-comparison}
    \footnotesize
    \setlength{\tabcolsep}{3pt}
    \begin{tabularx}{\linewidth}{@{}>{\raggedright\arraybackslash}p{0.2\linewidth}*{2}{>{\raggedright\arraybackslash}X}l>{\raggedright\arraybackslash}p{0.17\linewidth}@{}}
    \toprule
    Method & Context & Processing & Predicts & Conditioned on \\
    \midrule
    SimCLR / BYOL / DINO & augmented views & parallel & latent & --- \\
    MAE & visible patches & parallel & pixel & grid position \\
    I-JEPA & visible patches & parallel & latent & grid position \\
    CPC & past patches & causal, fixed scan & latent & scan step \\
    AIM & past patches & causal, fixed scan & pixel & scan step \\
    GQN & posed views & parallel & pixel & camera pose \\
    \midrule
    \textbf{CCPL (Ours)} & past glimpses & causal, random walk & latent & relative move \\
    \bottomrule
    \vspace{-4mm}
    
    \end{tabularx}
\end{table}

CCPL shares the predictive-learning motivation of these methods, but not the
joint-embedding implementation: it models frozen codec latents with a
generative flow objective, where I-JEPA predicts learned target embeddings and
describes itself as non-generative.  Its context is also a causal glimpse
trajectory rather than a masked crop, a multi-view embedding match, or a
passively observed video clip, and its conditioning variable is a continuous
planned movement.  Table~\ref{tab:ssl-comparison} places these side by side.  The relevant comparison is therefore not only the predictive loss, but whether
a frozen predictor can score unobserved locations well enough to train
acquisition.

Two rows deserve emphasis. CCPL's pretraining order follows a random walk,
not a learned policy, so on that axis it is no more adaptive than a random mask;
what differs is that its conditioning variable is a continuous movement, which
is what later permits querying at poses no trajectory supplied.  And GQN
already conditions generation on a query viewpoint, so queryability is not new
either---what CCPL adds is accumulating that queryable history feature causally, one
partial glimpse at a time, and then reusing it to choose the next observation.

\subsection{Latent world models and recurrent mixers}

Latent dynamics models predict compressed future observations.
Denoising diffusion models and flow matching provide conditional generative
objectives~\citep{ho2020denoising,lipman2023flow}.  Our realization uses
conditional flow matching over next-glimpse codec latents; flow matching itself
is not the contribution.

Linear attention compresses history into a fixed-size recurrent state.
Gated DeltaNet-2 stores a matrix state and updates it with a gated delta rule
whose erase and write gates are channel-wise and
independent~\citep{hatamizadeh2026gdn2}.  Length failures in recurrent models
have been linked to unexplored states; state passing broadens attainable
recurrent states during training~\citep{ruiz2025statepassing}.  In this paper,
Gated DeltaNet-2 is the mixer inside the MambaEye encoder, and
Section~\ref{sec:variable-size} tests the frozen model beyond its training
length.

%We distinguish static-image sensor simulation (cropping a photograph) from embodied navigation or novel-view synthesis.  ``Causal'' means no future-observation leakage into the recurrent feature; it is not causal inference.  ``Continuous'' refers to action variables, not continuous time.

\end{document}